%% file: main.tex
\documentclass[10pt,twocolumn,letterpaper]{article}
\usepackage[pagenumbers]{cvpr}
\newcommand{\arxivversion}{}

\definecolor{cvprblue}{rgb}{0.21,0.49,0.74}
\usepackage[pagebackref,breaklinks,colorlinks,allcolors=cvprblue]{hyperref}

\def\confName{CVPR}
\def\confYear{2027}

\newcommand{\methodName}{PHOIR}
\newcommand{\datasetName}{SynEgoHOI}

\usepackage{booktabs,multirow,graphicx}
\usepackage[table]{xcolor}
\usepackage{tabularx}
\usepackage{colortbl}
\usepackage{pifont}
\definecolor{cmarkgreen}{RGB}{0,150,0}
\definecolor{xmarkred}{RGB}{200,0,0}
\newcommand{\cmark}{\textcolor{cmarkgreen}{\ding{51}}}
\newcommand{\xmark}{\textcolor{xmarkred}{\ding{55}}}

\definecolor{bestblue}{RGB}{207,226,255}
\definecolor{secondblue}{RGB}{242,248,255}
\newcommand{\bestscore}[1]{\cellcolor{bestblue}#1}
\newcommand{\secondscore}[1]{\cellcolor{secondblue}#1}

\title{PHOIR: Point-Based Hand-Object Interaction Reconstruction\\in World Space from Egocentric Videos}

\author{
Jiahe Zhu$^{1,2,\ast}$ \quad Boyao Zhou$^{2,\#,\dagger}$ \quad Shunyuan Zheng$^{2}$ \quad Yujun Shen$^{2}$\\
Jing Tian$^{1}$ \quad Xun Cao$^{1}$ \quad Hao Zhu$^{1,\dagger}$\\[3pt]
{\normalsize $^{1}$Nanjing University \qquad $^{2}$Ant Group}%
}

\makeatletter
\newcommand{\blfootnote}[1]{%
  \begingroup
  \renewcommand{\thefootnote}{}%
  \renewcommand{\@makefntext}[1]{\setlength{\parindent}{0pt}\noindent##1}%
  \footnotetext[0]{#1}%
  \endgroup
}
\makeatother

\begin{document}
\twocolumn[{%
\renewcommand\twocolumn[1][]{#1}%
\ifdef{\nolinenumbers}{\nolinenumbers}{}%
\setlength{\topsep}{0pt}
\maketitle
\vspace{-\baselineskip}
\begin{center}
	\centering
	\captionsetup{type=figure}
	\includegraphics[width=\textwidth]{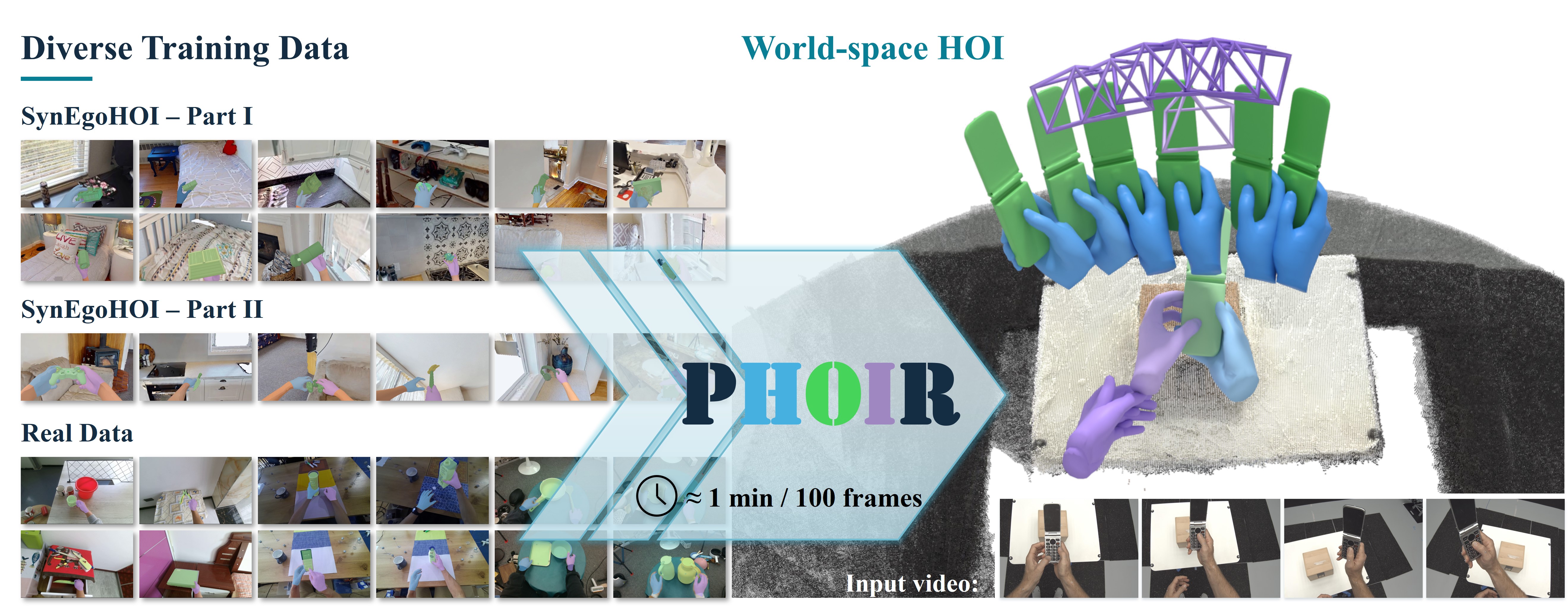}
	\captionof{figure}{We propose \methodName{}, a method that reconstructs 3D hand-object interaction in world space from egocentric RGB videos. Trained on diverse data, the \methodName{} model provides accurate initializations of the hands and object. With lightweight optimization, \methodName{} reconstructs 3D hand-object interaction from a 100-frame video in about one minute.}
	\label{fig:context_frames}
\end{center}%
}]

\iftoggle{cvprfinal}{%
  \blfootnote{%
    $\ast$ Work done during an internship at Ant Group.\\
    \# Project lead.\ $\dagger$ Co-corresponding authors.%
  }%
}{}

\input{sec/0_abstract}
\input{sec/1_intro}
\input{sec/2_related}
\input{sec/3_method}
\input{sec/4_exp}
\input{sec/5_conclusion}
\input{sec/6_acknowledgments}

{
    \small
    \bibliographystyle{ieeenat_fullname}
    \bibliography{main}
}

\input{sec/X_supp}

\end{document}

%% file: sec/0_abstract.tex
\begin{abstract}
We present Point-based Hand-Object Interaction Reconstruction (\methodName{}), which recovers 3D Hand-Object Interaction (HOI) in world space from monocular egocentric videos.
Recent state-of-the-art methods align hands and objects with 2D image evidence through heavy test-time optimization and reduce observed 3D geometry to an auxiliary cue.
Instead, we build on a 3D reconstruction foundation model and ground HOI reconstruction in the hand and object geometry.
Specifically, we design a transformer model to predict hand landmarks and complete partial object points into topology-consistent point clouds.
Since each landmark and completed point tracks the same point on the hand or object across frames, the resulting correspondence yields closed-form 6-DoF object poses and makes fitting MANO to the landmarks efficient.
This accurate initialization enables lightweight optimization, which makes \methodName{} more than an order of magnitude faster than optimization-heavy baselines.
To increase the diversity of objects used to train the proposed model, we develop an automated synthetic data pipeline and construct the \datasetName{} dataset.
Experiments show that \methodName{} achieves superior zero-shot accuracy on ARCTIC and HO-Cap.
\ifdefined\arxivversion
Project~page: \mbox{\small\url{https://zjh21.github.io/PHOIR/}}.
\par\vspace{-\baselineskip}%
\fi
\end{abstract}

%% file: sec/1_intro.tex
\section{Introduction}
\label{sec:intro}

Head-mounted cameras enable capturing how people interact with everyday objects using one or both hands from a first-person perspective. Reconstructing 3D Hand-Object Interaction (HOI) from monocular egocentric videos supports a wide range of applications, including motion capture for first-person game production, interaction in augmented reality (AR), and imitation learning for dexterous robotic manipulation. However, recovering spatially and temporally coherent 3D HOI is highly challenging because it requires jointly estimating camera trajectories, articulated hand poses, 3D object shapes, and 6-DoF object poses in a consistent world coordinate system under frequent camera motion and severe mutual occlusions.

Recent 3D reconstruction foundation models~\cite{da3, vggt_omega} predict robust world-space geometry that partially reveals hand-object pose and motion. However, state-of-the-art HOI reconstruction pipelines~\cite{agile, grag, choir} track a generated object by aligning it with 2D image evidence frame by frame and use 3D geometry only as an auxiliary cue for placement. Their heavy optimization pipelines are time-consuming and may settle on poses that match the image but are wrong in 3D. 4D reconstruction and point tracking methods~\cite{spatialtrackerv2, d4rt, vdpm, 4rc, sm4rt} offer a feed-forward alternative, since relative 6-DoF rigid motion is determined by as few as three non-collinear tracked points. Yet they typically regress motion from a source frame as point-wise displacements, which need not match the geometry observed in the target frame. Consequently, object pose tracking degrades rapidly under large translations and out-of-plane rotations.

In this work, we propose \textbf{P}oint-based \textbf{H}and-\textbf{O}bject \textbf{I}nteraction \textbf{R}econstruction (\textbf{\methodName{}}), a framework that grounds HOI reconstruction in world-space hand and object geometry (\cref{fig:context_frames}).
We leverage \mbox{VGGT-$\Omega$}~\cite{vggt_omega} as the backbone to reconstruct a global 4D scene from the egocentric video, in which the hands and the object are located.
From the segmented hand and object regions of every frame, we sample tokens with features and 3D positions from \mbox{VGGT-$\Omega$}.
We further design an HOI transformer, in which hand and object queries attend to these tokens and jointly reason about the hands and object across frames.
The hand queries are decoded into 3D landmarks on the MANO~\cite{mano} template together with their contact and visibility states.
Meanwhile, the object queries complete the partial object points reconstructed by the aforementioned backbone into a topology-consistent point cloud of the entire object in every frame.
Instead of regressing point displacements from a source frame as in 4D reconstruction methods~\cite{d4rt, vdpm, 4rc}, we track object pose by aligning these completed points across frames.
With the completed geometry of every frame in a consistent point order, 6-DoF object poses can be solved in closed form.
This representation simplifies network prediction because the model only needs to complete the geometry observed in each frame, rather than predict where points in a distant source frame move.
As the landmarks and completed points are already close to the final reconstruction, and the landmark contact states provide additional cues, \methodName{} requires only lightweight optimization to refine image alignment and physical plausibility.

Training such a model requires 3D supervision across diverse objects, which existing real-world egocentric HOI datasets cannot provide. We therefore build an automated synthetic data curation pipeline that augments raw, textureless hand and object meshes with arms, textures, backgrounds, and egocentric cameras. The resulting dataset, \datasetName{}, contains 18K interaction clips ($\sim$3.0M frames), covering 5K object shapes and 18K object textures, together with precise annotations of camera parameters, depth, hand poses, and object poses, which can contribute to the research community.

In summary, our main contributions are as follows:
\begin{itemize}
\item We propose \methodName{}, which grounds 3D HOI reconstruction in the hand and object geometry observed in every frame and recovers world-space HOI from egocentric videos accurately and efficiently.

\item We design a point-based transformer that predicts hand landmarks and completes partial object points into topology-consistent point clouds, whose fixed order allows 6-DoF object poses to be solved in closed form.

\item We introduce \datasetName{}, a synthetic egocentric HOI dataset built with an automated curation pipeline, which substantially expands the object diversity available for training generalizable HOI reconstruction models.

\item Leveraging accurate feed-forward initialization, we design a lightweight optimization pipeline. In zero-shot evaluation, \methodName{} is over an order of magnitude faster than optimization-based pipelines and tracks object poses more accurately.
\end{itemize}

%% file: sec/2_related.tex
\section{Related Work}
\label{sec:related}

\noindent\textbf{Hand and Body Reconstruction.}
Parametric models~\cite{smpl, mano, smplx} represent human bodies and hands with compact shape and pose parameters. In recent years, feed-forward regressors trained on large-scale data have become increasingly accurate~\cite{multi_hmr, hamer, wilor}. For hands, Dyn-HaMR~\cite{dyn_hamr} and HaWoR~\cite{hawor} recover world-space hand motion with SLAM-based camera trajectories.
MINT~\cite{mint} builds a scalable pseudo-labeling pipeline to directly target world-space hand reconstruction in egocentric videos.
Building on feed-forward 3D reconstruction, Human3R~\cite{human3r} and UniSH~\cite{unish} jointly recover human bodies, scenes, and cameras. Rather than directly regressing model parameters, ETCH~\cite{etch} and OmniFit~\cite{omnifit} first predict body landmarks and then fit SMPL(-X)~\cite{smpl, smplx} to them. Inspired by these methods, \methodName{} predicts 3D landmarks on the MANO template from partial hand points in world space and fits MANO to them.

\begin{figure*}[!t]
	\centering
	\includegraphics[width=\textwidth]{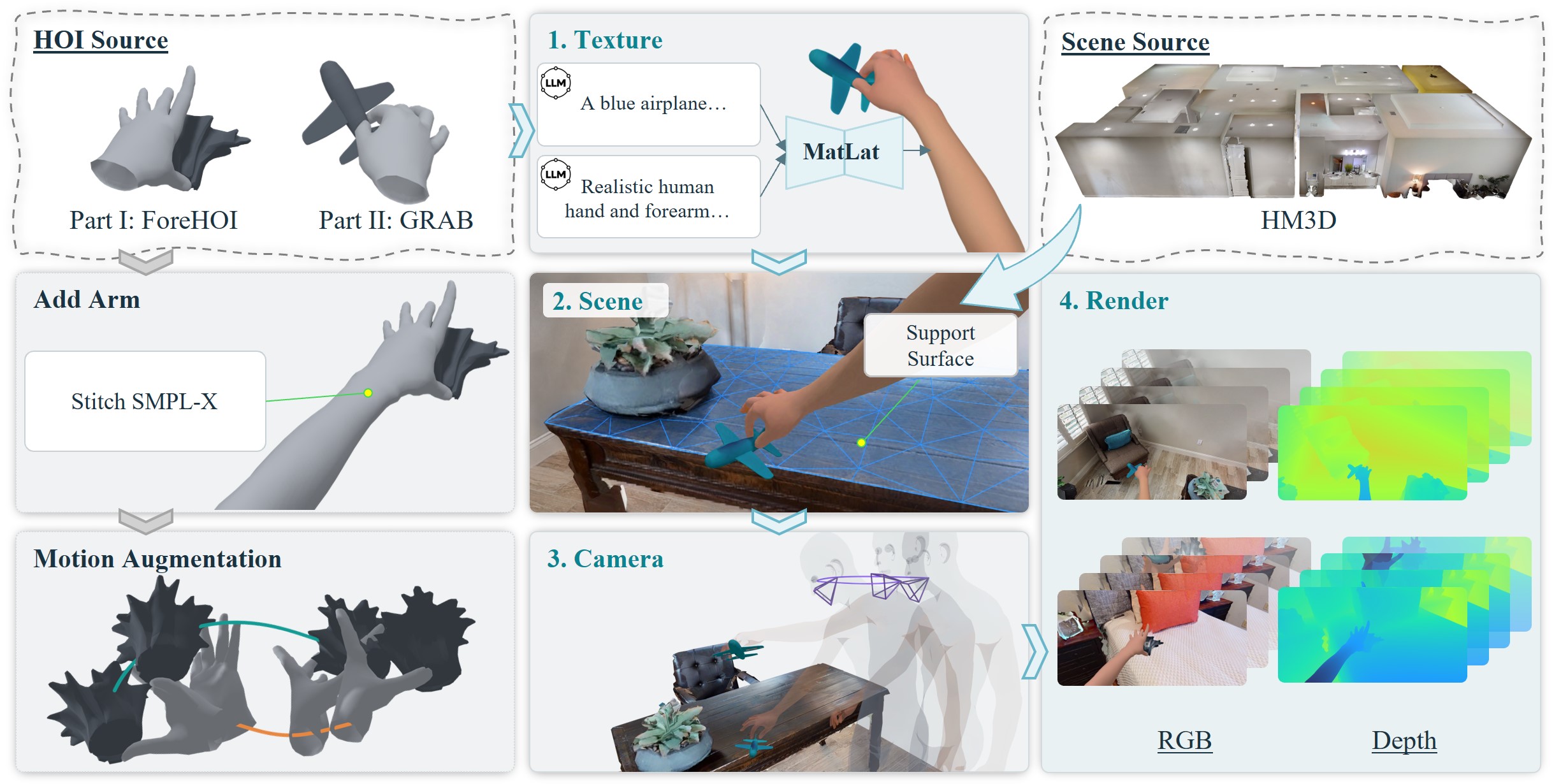}
    \caption{Curation pipeline of \datasetName{}. From raw HOI sequences provided by ForeHOI~\cite{forehoi}, we first add arms and augment hand-object motion while keeping the grasp pose fixed. Then, we texture the hands, arms, and objects of GRAB~\cite{grab} and the enhanced ForeHOI sequences. We place objects on support surfaces in HM3D~\cite{hm3d} and synthesize egocentric cameras near SMPL-X heads. Finally, we render egocentric RGB and depth videos.}
	\label{fig:data_pipeline}
\end{figure*}

\noindent\textbf{Feed-forward 3D Reconstruction.}
Since DUSt3R~\cite{dust3r} introduced point map regression, feed-forward models such as VGGT~\cite{vggt} jointly predict camera parameters and dense geometry, matching or surpassing classical Structure-from-Motion (SfM). VGGT-$\Omega$~\cite{vggt_omega} further improves reconstruction in the presence of moving content. 4D reconstruction models additionally represent scene motion through dynamic point maps~\cite{dpm, vdpm}, trajectory fields~\cite{traceanything}, scene flow~\cite{any4d}, or query-based decoding of any pixel at any time~\cite{d4rt, 4rc, uniquery4r}. \methodName{} builds on VGGT-$\Omega$ to lift the hand and object regions of every frame into world space.

\noindent\textbf{Object Pose Tracking.} Generalizable pose estimators for novel objects~\cite{gen6d, bundletrack, bundlesdf, foundationpose} rely on CAD models, reference views, or depth. More recently, ProxyPose~\cite{proxypose} tracks the relative 6-DoF motion of a queried pixel in RGB videos via video-to-video translation. 4D reconstruction models are also natural candidates for object tracking. DPM~\cite{dpm} explicitly evaluates object pose tracking, and SM4RT~\cite{sm4rt} directly predicts rigid $\mathrm{SE}(3)$ motion bases.
However, they require predicting point displacements from source to target, which do not reliably match target-frame geometry, especially under the large object motions common in HOI videos.
By contrast, inspired by weakly supervised shape completion~\cite{weakly_pcc}, \methodName{} completes object points into topology-consistent point clouds in each frame while also supporting closed-form solutions for object poses.

\noindent\textbf{Hand-Object Interaction Reconstruction.}
Early template-free HOI reconstruction methods~\cite{diffhoi, hold, bigs, magichoi} optimize per-sequence neural implicit or Gaussian representations. However, most of them depend on fragile SfM initialization. Recent works instead assemble foundation models to remove the dependence on SfM. AGILE~\cite{agile} generates a textured object mesh via agent-guided synthesis, initializes the object pose with FoundationPose~\cite{foundationpose}, and propagates it frame by frame with silhouette and image feature losses. GraG~\cite{grag} tracks an object generated by \mbox{SAM 3D}~\cite{sam3d} by aligning a Sum-of-Gaussians representation with the image, and CHOIR~\cite{choir} refines hand-object placement with a generative flow-matching model before contact-aware optimization. These pipelines align the object with 2D image evidence and use 3D geometry only as an auxiliary cue. Their frame-by-frame optimization takes tens of minutes to hours per video and is prone to local minima. HOPformer~\cite{epic_contact} constructs a large-scale HOI dataset, EPIC-Contact, and trains a feed-forward transformer, but it is limited to single frames and in-distribution generalization. In contrast, \methodName{} grounds hands and objects in the world-space geometry observed in every frame, requires only lightweight optimization, and generalizes zero-shot to unseen datasets.

%% file: sec/3_method.tex
\section{Method}
\label{sec:method}

\subsection{\datasetName{} Dataset}
\label{sec:dataset}

As shown in \cref{tab:dataset_comp}, existing annotated egocentric HOI datasets~\cite{fpha, h2o, hoi4d, arctic, taco, oakink2, hocap} have limited object diversity, since object meshes and poses are difficult to obtain. Larger datasets~\cite{holoassist, egoverse, egodex} scale up the number of clips and frames but do not provide the object annotations needed to train 3D HOI reconstruction.

We therefore build a synthetic data pipeline from ForeHOI~\cite{forehoi} and GRAB~\cite{grab} (\cref{fig:data_pipeline}). ForeHOI, derived from GraspXL~\cite{graspxl}, provides HOI sequences of 5K Objaverse~\cite{objaverse} objects. For each ForeHOI sequence, we stitch a \mbox{SMPL-X} forearm and upper arm to the MANO hand at the wrist following EVA-Tracker~\cite{eva_tracker}. From the grasp onward, we freeze the hand-object relative pose as if the object were held firmly, and augment the motion with a large translation (carrying the object across the body), a large rotation (inspecting its hidden side), or both. Half of the sequences are mirrored into left-hand interactions.

We then texture the hand-object meshes of GRAB and the enhanced ForeHOI with MatLat~\cite{matlat} from descriptions generated by an LLM~\cite{deepseek}, which vary across clips so that the same mesh receives different textures.
Following EgoInteract~\cite{egointeract}, we detect support surfaces in HM3D~\cite{hm3d} indoor scans. For each sequence, we place the lowest point of the hand-object trajectory at a random point on a support surface. Physically impossible placements, such as an object penetrating the scene mesh, are rejected and resampled. The egocentric camera is placed near the SMPL-X head with randomized intrinsics, aimed at the object, and smoothly perturbed to imitate natural head motion. Finally, we render egocentric RGB-D videos and hand-object masks paired with camera, MANO, and object annotations. See the supplementary material for more details.

\begin{table}[t!]
\centering
\caption{Comparison of egocentric HOI datasets. N/A means object annotations are unavailable. \# Frames counts egocentric frames. Datasets with a fisheye egocentric camera are excluded.}
\label{tab:dataset_comp}
\footnotesize
\setlength{\tabcolsep}{2.5pt}
\begin{tabular*}{\columnwidth}{@{\extracolsep{\fill}}l*{4}{c}@{}}
\toprule
Dataset & \# Clips & \# Frames & Ego Depth & \# Annotated objects \\
\midrule
FPHA~\cite{fpha}             & 1.2K & 105K  & \cmark & 4   \\
H2O~\cite{h2o}               & 184  & 114K  & \cmark & 8   \\
HOI4D~\cite{hoi4d}           & 4.0K & 2.4M  & \cmark & 800 \\
ARCTIC~\cite{arctic}         & 339  & 237K  & \xmark & 11  \\
TACO~\cite{taco}             & 2.5K & 400K  & \cmark & 196 \\
OakInk2~\cite{oakink2}       & 627  & 1.0M  & \xmark & 75  \\
HO-Cap~\cite{hocap}          & 64   & 73K   & \xmark & 64  \\
HoloAssist~\cite{holoassist} & 2.2K & 17.9M & \cmark & N/A \\
EgoVerse~\cite{egoverse}     & 80K  & 147M  & \xmark & N/A \\
EgoDex~\cite{egodex}         & 338K & 90M   & \xmark & N/A \\
\midrule
\multirow{2}{*}{SynEgoHOI (Ours)}
& \multirow{2}{*}{18K} & \multirow{2}{*}{3.0M} & \multirow{2}{*}{\cmark}
& 5K shapes \\
& & & & 18K textures \\
\bottomrule
\end{tabular*}
\end{table}

\subsection{Point-based HOI Reconstruction Model}

\begin{figure*}[!t]
	\centering
	\includegraphics[width=\textwidth]{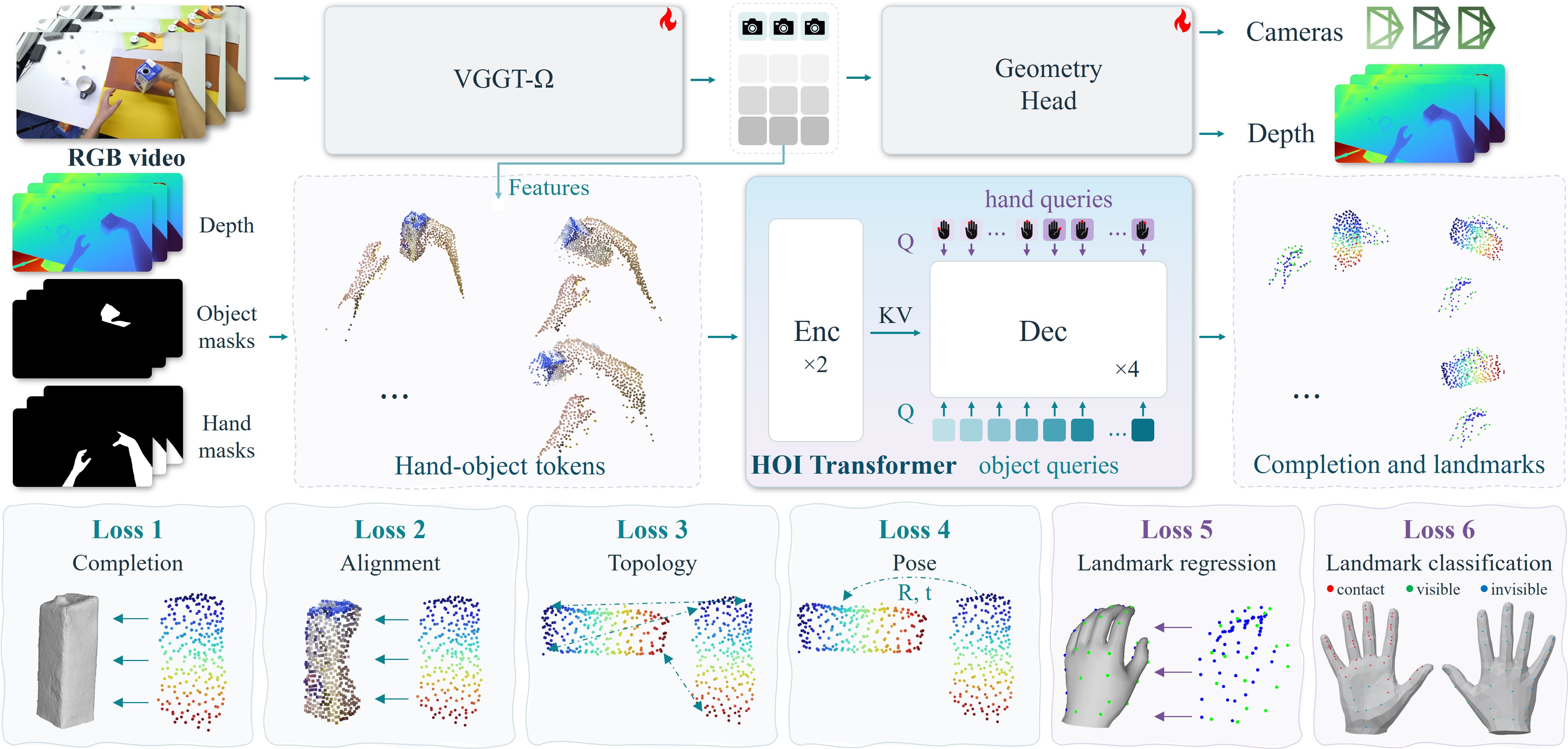}
    \caption{Architecture and major losses of the \methodName{} model. From a monocular egocentric RGB video, a fine-tuned VGGT-$\Omega$ predicts camera poses and depth. Points sampled within the object and hand masks are lifted to 3D and, with their image features, form hand-object tokens. In the HOI transformer, hand and object queries cross-attend to these tokens and are refined layer by layer into hand landmarks with contact/visibility states and ordered points completing the partial object. Beyond the basic completion loss, we encourage the completed points to align with the partial observations in all frames, share a consistent topology, and precisely reflect object transformations. Landmarks are supervised by regression and classification losses.}
	\label{fig:method_pipeline}
\end{figure*}

\noindent\textbf{Model Architecture.}
As shown in \cref{fig:method_pipeline}, \methodName{} first predicts camera poses and depth from a monocular egocentric RGB video with a fine-tuned VGGT-$\Omega$. We segment the object with SAM 2~\cite{sam2} and the hands and arms with InterFormer~\cite{interformer}. We lift pixels within the masks to 3D using depth and camera parameters and then use farthest point sampling to select $N=512$ object points and $N$ hand points per frame. Their coordinates $\mathbf{x}$, in the first camera's space (taken as world space), are centered per frame and scaled per clip. We use ground-truth (GT) depth and cameras during training and predicted values at inference. Each of the $2N$ tokens combines features from four VGGT-$\Omega$ aggregator layers, frozen DINO~\cite{dino} features of a high-resolution crop, Fourier-encoded coordinates, and a learnable hand/object embedding. For an object point $\mathbf{x}$ lifted from pixel $(u,v)$ of frame $t$, its token is
\begin{equation}
\mathbf{z}_o=\big[\mathbf{F}_t(u,v),\,\mathbf{F}^{\text{dino}}_t(u,v),\,\gamma(\mathbf{x}),\,\mathbf{e}_o\big],
\label{eq:token}
\end{equation}
where $\mathbf{F}_t$ and $\mathbf{F}^{\text{dino}}_t$ denote the VGGT-$\Omega$ aggregator and DINO features, $\gamma$ the Fourier encoding, and $\mathbf{e}_o$ the object embedding. Hand tokens $\mathbf{z}_h$ are constructed likewise with the hand embedding $\mathbf{e}_h$.

Next, an HOI transformer, the core part of the \methodName{} model, takes the hand-object tokens as input. It has two encoder layers, which apply per-frame self-attention among the tokens, and four decoder layers. The decoder has 256 learnable object queries $\mathbf{q}_o$ and 80 learnable hand queries $\mathbf{q}_h$ per hand, one for each MANO landmark. Landmarks, as shown in Loss 6 of \cref{fig:method_pipeline}, are MANO vertices selected along the finger midlines, on the palm, and on the back of the hand. Each decoder layer first applies cross-attention from the queries to the encoded tokens of the same frame:
\begin{equation}
\mathbf{q}_\ast\leftarrow\mathbf{q}_\ast+\operatorname{CrossAttn}\big(\mathbf{q}_\ast,\{\mathbf{z}_h,\mathbf{z}_o\}\big),\quad\ast\in\{h,o\},
\label{eq:cross_attn}
\end{equation}
where all $2N$ encoded tokens $\{\mathbf{z}_h,\mathbf{z}_o\}$ of the frame serve as keys and values. It then applies self-attention among all queries within a frame and temporal attention, which links only the same query across frames.

The object completions $\mathbf{p}$ in frame $t$ are initialized on a sphere scaled by the extent of the observed object points and centered at their per-frame centroid, thus grounding each frame's completion in its observation, no matter how far the hands and object move. The $80\times2$ landmarks $\boldsymbol{\ell}$ are initialized on two side-by-side spheres. After the attention modules, an MLP predicts an offset for each position, yielding intermediate landmarks and object points after every layer:
\begin{equation}
\mathbf{p}\leftarrow\mathbf{p}+\operatorname{MLP}(\mathbf{q}_o),\qquad\boldsymbol{\ell}\leftarrow\boldsymbol{\ell}+\operatorname{MLP}(\mathbf{q}_h).
\label{eq:update}
\end{equation}
The last layer's output, de-normalized to world space, is the final prediction. A linear head on the final hand queries classifies each landmark as in-contact, visible, or invisible to guide the optimization.

\noindent\textbf{Training Recipe.}
Completed points have no point-wise targets. Instead, complementary losses (\cref{fig:method_pipeline}) establish the inter-frame correspondence needed to solve object poses in closed form via Kabsch alignment. Let $\mathbf{p}_t^k$ be the $k$-th completed point in frame $t\in\{1,\dots,T\}$, $\mathbf{c}_t^k$ its counterpart in the canonical frame under the inverse GT object pose, and $\mathbb{E}$ the empirical mean. The completion loss requires the completed points to lie on and cover the GT surface $\mathcal{S}$:
\begin{equation}
\mathcal{L}_{\text{comp}}=\mathbb{E}_{t,k}\,d(\mathbf{c}_t^k,\mathcal{S})+\mathbb{E}_{t,\mathbf{y}\in\mathcal{Y}}\min\nolimits_{k}\|\mathbf{y}-\mathbf{c}_t^k\|,
\label{eq:comp}
\end{equation}
where $d$ is the point-to-triangle distance and $\mathcal{Y}$ contains 2,048 points sampled on $\mathcal{S}$. The alignment loss encourages the completed object points to cover the partial observation $\mathcal{O}_t$ in every frame:
\begin{equation}
\mathcal{L}_{\text{align}}=\mathbb{E}_{t, \mathbf{o}\in\mathcal{O}_t}\min\nolimits_{k}\|\mathbf{o}-\mathbf{p}_t^k\|.
\label{eq:align}
\end{equation}

These two losses yield similar geometry across frames but not a consistent point order. The topology loss therefore encourages a fixed inter-point topology:
\begin{equation}
\mathcal{L}_{\text{topo}}=\mathbb{E}_{t>1,k}\big\|\operatorname{sg}(\hat{\mathbf{R}}_t)\,\tilde{\mathbf{p}}_1^k-\tilde{\mathbf{p}}_t^k\big\|^2,
\label{eq:topo}
\end{equation}
where $\hat{\mathbf{R}}_t$ is the Kabsch rotation from frame 1 to $t$, $\tilde{\mathbf{p}}_t^k$ is the frame-wise centered $\mathbf{p}_t^k$, and $\operatorname{sg}$ stands for stop-gradient. That is, it fits a rigid transform from the first-frame completion to frame $t$, applies it, and penalizes the remaining index-to-index differences. This admits a closed-form pose solution, but the same index may still slide over the surface of highly symmetric objects. For example, when a bottle spins about its axis, a non-rotating completion still lies on the surface in every frame. The pose loss therefore requires the completions under the inverse GT poses to coincide:
\begin{equation}
\mathcal{L}_{\text{pose}}=\mathbb{E}_{t,k}\big\|\mathbf{c}_t^k-\operatorname{sg}(\bar{\mathbf{c}}^k)\big\|,
\label{eq:pose}
\end{equation}
where $\bar{\mathbf{c}}^k$ is the mean of $\mathbf{c}_t^k$ over all frames. While the first three losses are mostly geometric, the pose loss encourages the model to exploit textural and temporal cues. Together, the four losses attach each query to one physical point of the object and make it follow the object through translation and rotation, allowing relative object poses to be tracked with the completed point clouds.

Landmarks are supervised with an L1 loss against the corresponding GT MANO vertices. Their states, learned with a focal loss, are in-contact for landmarks within 5\,mm of the object, and otherwise visible or invisible by a z-buffer test. One-way Chamfer losses pull in-contact landmarks to the completed object points and visible ones to the observed hand points. With self-attention between hand and object queries, these losses let hands and objects provide mutual context, so that the completion does not penetrate the grasping hand and contact landmarks lie on the object surface.

\begin{figure*}[t!]
	\centering
	\includegraphics[width=\textwidth]{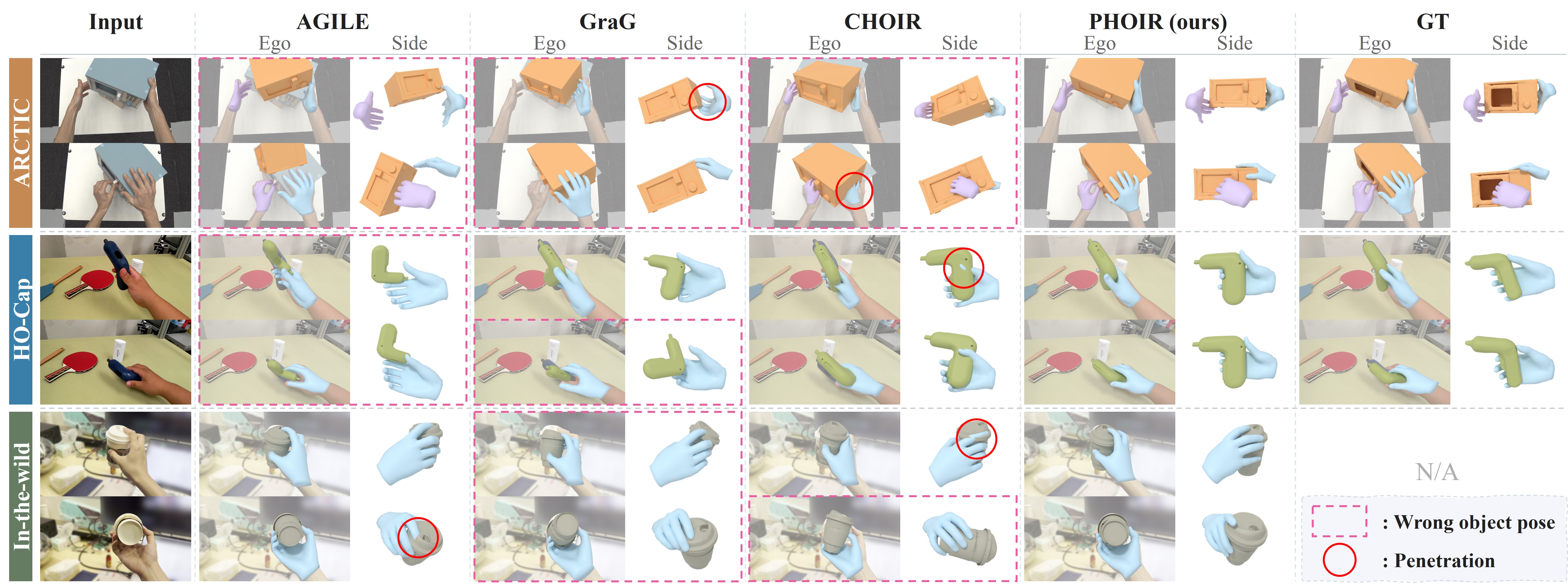}
    \caption{Qualitative comparison with optimization-based HOI reconstruction pipelines. Each clip is shown with two frames in consecutive rows. For each frame, the egocentric view shows image alignment, and the side view shows the hand-object interaction. Visible errors are highlighted as indicated by the legend. Results of \methodName{} are shown after optimization.}
	\label{fig:comp_exp}
\end{figure*}

All losses supervise the final layer and intermediate layers, with intermediate losses down-weighted. VGGT-$\Omega$ is jointly fine-tuned with camera and depth losses, except for its frozen DINO encoder.

\subsection{Lightweight Optimization}
Following CHOIR~\cite{choir}, for an input clip, we use \mbox{SAM 3D}~\cite{sam3d} to generate the object mesh and its first-frame pose. We then robustly fit its scale and translation to the observed object points at the pixels covered by its rendering. Kabsch on the indexed completions then gives object poses relative to the first frame. Hands with any landmark predicted as visible or in-contact are treated as present. Their MANO parameters, including shape, pose, scale, wrist rotation, and translation, are fitted to the landmarks using up to 60 Levenberg--Marquardt (LM) iterations.

Starting from this initialization, two optimization stages improve image alignment and physical plausibility. They rely on silhouette and geometric losses and never render a textured object as AGILE~\cite{agile} does. Both use an occlusion-aware silhouette loss $\mathcal{L}_{\text{sil}}$ that penalizes target-mask pixels not covered by the rendering and rendered pixels outside the union of hand and object masks. The first stage optimizes the first-frame object pose and scale, and then the 6-DoF poses of all frames with the scale fixed. It combines $\mathcal{L}_{\text{sil}}$ on the object mask, one-way distances from the observed and completed object points to the mesh surface as extra rotation cues, and an acceleration penalty for smoothness. The second stage fixes the object and optimizes MANO pose, wrist rotation, and translation, alternating with updates of contact probabilities initialized from the predicted states. It uses $\mathcal{L}_{\text{sil}}$ on the hand mask intersected with the initial MANO silhouette to exclude arms, one-way depth alignment, contact and penetration losses, and a regularizer toward the initial fit. Each stage runs at most 40 LM iterations. See the supplementary material for details.

%% file: sec/4_exp.tex
\section{Experiments}
\label{sec:exp}

\begin{table*}[t!]
\centering
\caption{Quantitative comparison of object pose tracking and hand-object interaction. We compare with object pose trackers (first block) and HOI reconstruction methods (second block). ARE and RPE\textsubscript{r} are in degrees. ATE, RPE\textsubscript{t}, and HOD are in mm. Pen.\ is in \%. $^{\dagger}$Static-camera methods supplied with cameras estimated by \methodName{}. $^{\ddagger}$Fine-tuned with the same training data as \methodName{}. \methodName{} w/o opt.\ uses Kabsch object poses and MANO fitted to the predicted landmarks. \colorbox{bestblue}{Best} and \colorbox{secondblue}{second-best} are highlighted. Time (s) is measured on a 100-frame video on an NVIDIA A6000 GPU, excluding segmentation and object generation for all methods.}
\label{tab:comparison}
\footnotesize
\setlength{\tabcolsep}{2.5pt}
\begin{tabularx}{\textwidth}{@{}l*{12}{>{\centering\arraybackslash}X}c@{}}
\toprule
\multirow{2}{*}{Method}
& \multicolumn{6}{c}{ARCTIC}
& \multicolumn{6}{c}{HO-Cap}
& \multirow{2}{*}{Time (s)$\downarrow$} \\
\cmidrule(lr){2-7}\cmidrule(lr){8-13}
& ARE$\downarrow$ & ATE$\downarrow$
& RPE\textsubscript{r}$\downarrow$ & RPE\textsubscript{t}$\downarrow$
& HOD$\downarrow$ & Pen.$\downarrow$
& ARE$\downarrow$ & ATE$\downarrow$
& RPE\textsubscript{r}$\downarrow$ & RPE\textsubscript{t}$\downarrow$
& HOD$\downarrow$ & Pen.$\downarrow$
& \\
\midrule

OpenD4RT~\cite{d4rt}
& 38.99 & 130.20 & 3.52 & 8.98 & -- & --
& 32.99 & 141.17 & 4.04 & 13.15 & -- & --
& 70.86 \\

V-DPM~\cite{vdpm}
& 24.34 & 46.67 & 3.22 & 6.21 & -- & --
& 15.41 & 28.54 & 2.23 & 3.52 & -- & --
& 48.15 \\

SM4RT~\cite{sm4rt}
& 33.92 & 72.38 & 4.14 & 8.82 & -- & --
& 29.53 & 67.83 & 1.96 & 7.35 & -- & --
& 23.38 \\

4RC~\cite{4rc}
& 23.67 & 53.04 & 6.94 & 12.59 & -- & --
& 21.30 & 52.22 & 4.30 & 9.91 & -- & --
& 41.25 \\

4RC$^{\ddagger}$~\cite{4rc}
& 25.65 & 39.07 & 4.61 & 7.44 & -- & --
& 16.60 & 26.96 & 2.82 & 4.92 & -- & --
& 42.49 \\

ProxyPose$^{\dagger}$~\cite{proxypose}
& 31.11 & 87.61 & 1.72 & 8.33 & -- & --
& 13.51 & 52.59 & 1.03 & 5.82 & -- & --
& 2078.73 \\

\midrule

AGILE$^{\dagger}$~\cite{agile}
& 67.68 & 111.68 & 3.69 & 20.00 & 45.11 & \secondscore{5.33}
& 20.60 & 48.80 & 1.90 & 8.10 & 4.43 & \secondscore{10.10}
& 11578.94 \\

GraG~\cite{grag}
& 26.82 & 123.16 & 7.07 & 27.21 & -- & --
& 36.66 & 112.89 & 6.78 & 24.37 & -- & --
& 1954.18 \\

CHOIR~\cite{choir}
& 28.83 & 109.62 & 1.79 & 6.38 & 2.07 & 18.02
& 26.71 & 83.68 & \secondscore{0.99} & 4.85 & \bestscore{0.15} & 17.38
& 4997.74 \\

HOPformer$^{\dagger}$~\cite{epic_contact}
& \bestscore{4.32} & \bestscore{24.33} & \secondscore{1.31} & 5.56 & \bestscore{0.31} & 9.47
& 56.26 & 113.15 & 13.39 & 37.25 & 33.38 & 10.38
& \secondscore{13.12} \\

\midrule

\textbf{\methodName{} w/o opt.}
& \secondscore{7.41} & 28.67
& 1.39 & \secondscore{3.11} & 4.64 & 18.16
& \bestscore{6.04} & \bestscore{24.73}
& 1.16 & \secondscore{2.47} & 0.29 & 17.70
& \bestscore{10.20} \\

\textbf{\methodName{}}
& 7.44 & \secondscore{28.34}
& \bestscore{1.05} & \bestscore{2.54} & \secondscore{0.48} & \bestscore{3.96}
& \secondscore{6.58} & \bestscore{24.73}
& \bestscore{0.91} & \bestscore{2.05} & \bestscore{0.15} & \bestscore{2.75}
& 55.02 \\

\bottomrule
\end{tabularx}
\end{table*}

\subsection{Experimental Setup}
\label{sec:setup}

\noindent\textbf{Implementation Details.}
The \methodName{} model is trained on \datasetName{} and three real-world datasets, HOI4D~\cite{hoi4d}, H2O~\cite{h2o}, and TACO~\cite{taco}. We train for 240K iterations with a batch size of 32 and oversample clips with large object rotations in the final 40K iterations. We resize each input frame to approximately $384^2$ pixels.

\noindent\textbf{Evaluation Data.}
We perform zero-shot evaluation on ARCTIC~\cite{arctic} and HO-Cap~\cite{hocap}, neither of which is used for training. ARCTIC contains 11 articulated objects. For each object, we sample two clips in which (1) the object articulation stays fixed, (2) the duration exceeds 2\,s, and (3) the GT object translation exceeds 100\,mm or the rotation exceeds 60$^\circ$. HO-Cap videos show a subject interacting with multiple rigid objects one at a time. We split them into clips, each containing a single manipulated object, and randomly select 20 clips of 20 different objects under the same motion criterion. We additionally collect in-the-wild videos for qualitative comparison.

\noindent\textbf{Metrics.} For object pose tracking, we follow ProxyPose~\cite{proxypose} and report the Absolute Rotation Error (ARE), the Absolute Translation Error (ATE), and the Relative Pose Errors in rotation (RPE\textsubscript{r}) and translation (RPE\textsubscript{t}). Poses are evaluated relative to the first frame. For hands, we follow the optimization-based HOI reconstruction methods~\cite{agile, grag, choir} and report the root-relative Mean Per-Joint Position Error (MPJPE). We also measure world-space MPJPE (W-MPJPE) following HaWoR~\cite{hawor}. To measure contact and penetration, we follow CHOIR~\cite{choir} and calculate Hand-Object Distance (HOD) and Penetration Ratio (Pen.). We also measure camera pose estimation using standard Area Under the Curve (AUC) at 3$^\circ$ and 30$^\circ$ thresholds.

\subsection{Comparisons}
\label{sec:comparison}

\noindent\textbf{Feed-forward Object Tracking.}
In \cref{tab:comparison}, we first compare with feed-forward methods that can track object motion~\cite{d4rt, vdpm, sm4rt, 4rc, proxypose}, with implementation details in the supplementary
material. None of them reliably tracks object poses under the large translations and rotations in HOI videos. Their lowest ARE is 23.67$^\circ$ on ARCTIC and 13.51$^\circ$ on HO-Cap, whereas \methodName{} reaches 7.41$^\circ$ and 6.04$^\circ$ without optimization. ProxyPose~\cite{proxypose} has low relative rotation errors, but its large absolute errors indicate accumulating drift. Fine-tuning 4RC~\cite{4rc} on our training data improves it on most metrics, yet it still lags behind \methodName{}, which shows that both training data and model design matter.

\noindent\textbf{3D HOI Reconstruction.}
We also compare with optimization-based HOI pipelines~\cite{agile, grag, choir} and the single-frame feed-forward HOPformer~\cite{epic_contact}. GraG~\cite{grag} is a single-hand method, but we measure HOD and Pen.\ on both hands, so the two scores are not reported.
\methodName{} outperforms all optimization-based baselines on object pose. Even without optimization, its AREs of 7.41$^\circ$ and 6.04$^\circ$ beat the best of these baselines (26.82$^\circ$ and 20.60$^\circ$). Optimization leaves ARE and ATE almost unchanged and mainly improves RPE, HOD, and Pen., confirming that the accuracy of \methodName{} comes from its geometry-grounded feed-forward predictions. HOPformer, trained on ARCTIC, tracks objects better there but fails to generalize to HO-Cap.

\Cref{fig:comp_exp} shows qualitative comparisons with optimization-based HOI reconstruction pipelines. As SAM 3D~\cite{sam3d}, adopted by GraG and CHOIR, produces faithful meshes from the first frames of the evaluation clips, we use the generated mesh as the geometry template for all methods in \cref{fig:comp_exp} and focus solely on pose estimation.
Aligning the object with 2D image evidence can match the image yet converge to a wrong 3D pose. For instance, AGILE and GraG fit the electric screwdriver in the HO-Cap clip in a flipped orientation, and CHOIR is prone to hand-object penetration. In contrast, \methodName{} generalizes to both unseen datasets with physically plausible interactions.

\begin{table}[t!]
\centering
\caption{Quantitative comparison of MANO estimation. All metrics are in mm. Markers and highlighting follow \cref{tab:comparison}.}
\label{tab:mano_comparison}
\footnotesize
\setlength{\tabcolsep}{2.5pt}
\begin{tabularx}{\columnwidth}{@{}l*{4}{>{\centering\arraybackslash}X}@{}}
\toprule
\multirow{2}{*}{Method}
& \multicolumn{2}{c}{ARCTIC} & \multicolumn{2}{c}{HO-Cap} \\
\cmidrule(lr){2-3}\cmidrule(l){4-5}
& MPJPE$\downarrow$ & W-MPJPE$\downarrow$ & MPJPE$\downarrow$ & W-MPJPE$\downarrow$ \\
\midrule
HaWoR~\cite{hawor}                        & 18.83 & 153.63 & \secondscore{22.32} & 569.06 \\
Dyn-HaMR~\cite{dyn_hamr}                  & 21.03 & 98.60 & \bestscore{21.15} & \secondscore{81.37} \\
MINT~\cite{mint}                          & 24.15 & 111.42 & 26.39 & 137.97 \\
AGILE$^{\dagger}$~\cite{agile}            & \secondscore{12.89} & 93.74 & 27.33 & 98.98 \\
CHOIR~\cite{choir}                        & 51.52 & 133.99 & 56.97 & 105.93 \\
HOPformer$^{\dagger}$~\cite{epic_contact} & \bestscore{10.51} & \secondscore{53.09} & 47.35 & 138.47 \\
\midrule
\textbf{PHOIR}                            & 22.97 & \bestscore{52.40} & 22.61 & \bestscore{65.81} \\
\bottomrule
\end{tabularx}
\end{table}

\noindent\textbf{MANO Estimation.} In \cref{tab:mano_comparison}, we compare with dedicated world-space MANO estimators~\cite{hawor, dyn_hamr, mint} and HOI reconstruction methods~\cite{epic_contact, agile, choir}. \methodName{} performs on par with dedicated MANO estimators in hand articulation and leads in world-space hand reconstruction. We attribute the latter to geometry grounding, since the landmarks of every frame are predicted from the hand points observed in that frame.

\begin{table}[t!]
\centering
\caption{Quantitative comparison of camera pose estimation. AUC is reported in \%. Highlighting follows \cref{tab:comparison}.}
\label{tab:camera_comparison}
\footnotesize
\setlength{\tabcolsep}{2.5pt}
\begin{tabularx}{\columnwidth}{@{}l*{4}{>{\centering\arraybackslash}X}@{}}
\toprule
\multirow{2}{*}{Method}
& \multicolumn{2}{c}{ARCTIC} & \multicolumn{2}{c}{HO-Cap} \\
\cmidrule(lr){2-3}\cmidrule(l){4-5}
& AUC@3$^\circ{\uparrow}$ & AUC@30$^\circ{\uparrow}$ & AUC@3$^\circ{\uparrow}$ & AUC@30$^\circ{\uparrow}$ \\
\midrule
HaWoR~\cite{hawor}              & 2.78 & 29.99 & 2.02 & 23.21 \\
Dyn-HaMR~\cite{dyn_hamr}        & 1.11 & 18.48 & 0.40 & 18.69 \\
MINT~\cite{mint}                & 0.25 & 11.77 & 0.08 & 12.40 \\
\midrule
OpenD4RT~\cite{d4rt}            & 0.27 & 13.75 & 0.09 & 12.04 \\
V-DPM~\cite{vdpm}               & 2.38 & 46.46 & 2.39 & 30.85 \\
SM4RT~\cite{sm4rt}              & 2.21 & 44.54 & 2.84 & 31.95 \\
4RC~\cite{4rc}                  & 1.58 & 48.08 & \secondscore{3.24} & \bestscore{32.46} \\
VGGT-$\Omega$~\cite{vggt_omega} & \secondscore{7.66} & \secondscore{62.71} & \bestscore{3.55} & 31.13 \\
\midrule
\textbf{PHOIR}                  & \bestscore{12.79} & \bestscore{79.15} & 2.98 & \secondscore{32.34} \\
\bottomrule
\end{tabularx}
\end{table}

\noindent\textbf{Camera Pose Estimation.} \Cref{tab:camera_comparison} reports the camera pose accuracy of world-space MANO estimators and 4D reconstruction models. Among existing methods, VGGT-$\Omega$ achieves the best overall results. By fine-tuning \mbox{VGGT-$\Omega$}, \methodName{} generally improves its performance and ranks among the best-performing methods for egocentric camera pose estimation.

\noindent\textbf{Runtime.}
On a 100-frame video (\cref{tab:comparison}), feed-forward inference of \methodName{}, including MANO fitting, takes 10.2\,s, faster than all 4D reconstruction models, mainly because its input resolution is 384 versus around 512 for most of them. With both optimization stages, it finishes in 55.02\,s, on par with the feed-forward 4D reconstruction models and $35\times$ to $210\times$ faster than optimization-heavy HOI pipelines.

\subsection{Ablation Study}
\label{sec:ablation}

\begin{table}[t!]
\centering
\caption{Ablation study results. Units and highlighting follow \cref{tab:comparison,tab:mano_comparison}.}
\label{tab:ablation}
\footnotesize
\setlength{\tabcolsep}{2.5pt}
\begin{tabularx}{\columnwidth}{@{}X*{6}{c}@{}}
\toprule
\multirow{2}{*}{Variant}
& \multicolumn{3}{c}{ARCTIC}
& \multicolumn{3}{c}{HO-Cap} \\
\cmidrule(lr){2-4}\cmidrule(l){5-7}
& ARE$\downarrow$ & ATE$\downarrow$ & MPJPE$\downarrow$
& ARE$\downarrow$ & ATE$\downarrow$ & MPJPE$\downarrow$ \\
\midrule

(a) Real only
& 21.93 & 55.52 & 26.15
& 13.93 & 39.60 & 35.16 \\

(b) Synthetic only
& 10.44 & 47.36 & 47.43
& 9.06 & 56.11 & 40.24 \\

(c) w/o oversampling
& \secondscore{8.96} & 30.43 & 23.42
& \secondscore{7.12} & 26.43 & \secondscore{24.21} \\

(d) Image-grounded
& 28.42 & 36.34 & 25.30
& 17.48 & 26.35 & 27.15 \\

(e) Parameter-based
& 27.16 & 36.52 & 23.81
& 17.13 & 30.22 & 24.46 \\

(f) w/o temporal
& 9.10 & \secondscore{28.93} & 24.79
& 7.40 & 27.28 & 26.07 \\

(g) w/o context
& 9.20 & 32.79 & \secondscore{23.03}
& 7.18 & \bestscore{24.43} & 24.52 \\

\midrule

\textbf{Full model}
& \bestscore{8.80} & \bestscore{28.74} & \bestscore{22.95}
& \bestscore{6.75} & \secondscore{25.21} & \bestscore{23.94} \\

\bottomrule
\end{tabularx}
\end{table}

\Cref{tab:ablation} reports the ablation results. All variants are trained for 100K iterations with a batch size of 8. \textbf{Full model} has the same architecture and training data as the final \methodName{} model. Rotation-heavy clips are oversampled after 90K iterations in all variants except (c). Here we evaluate without optimization so that it cannot mask errors of the feed-forward model.

\noindent\textbf{Training Data.}
Variants (a) and (b) are trained only on the three real datasets and only on \datasetName{}, respectively. Neither matches the full model overall, which shows that real and synthetic data are complementary.
The real datasets are limited in object diversity, scene diversity, motion range, and annotation accuracy, so (a) generalizes poorly.  Variant (b) predicts object rotation well, but its object translation and hand poses degrade considerably due to the domain gap. In (c), disabling the oversampling of rotation-heavy clips causes a moderate yet consistent degradation on all metrics.

\noindent\textbf{Model Design.}
In (d), we predict landmarks and object completions from 2D image features, thus shifting \methodName{}'s design from geometry-grounded to image-grounded. The severely degraded results reflect the importance of explicitly lifting the hand and object to 3D.
In (e), the model directly regresses MANO parameters and 6-DoF object poses relative to the first frame instead of points. This variant yields much larger rotation errors on both datasets. We hypothesize that direct regression extrapolates poorly to unseen rotations, whereas completion only needs to match the geometry observed in each frame. Landmark-based prediction also gives more accurate hands than direct MANO regression.
In (f), disabling temporal attention of the queries leads to a drop in performance, especially on MANO estimation.
In (g), we disable the self-attention between hand and object queries, so that object completion and landmark prediction proceed independently. Object rotation and hand pose become less accurate on both datasets, which confirms the benefit of joint prediction.

\begin{figure}[!t]
	\centering
	\includegraphics[width=\columnwidth]{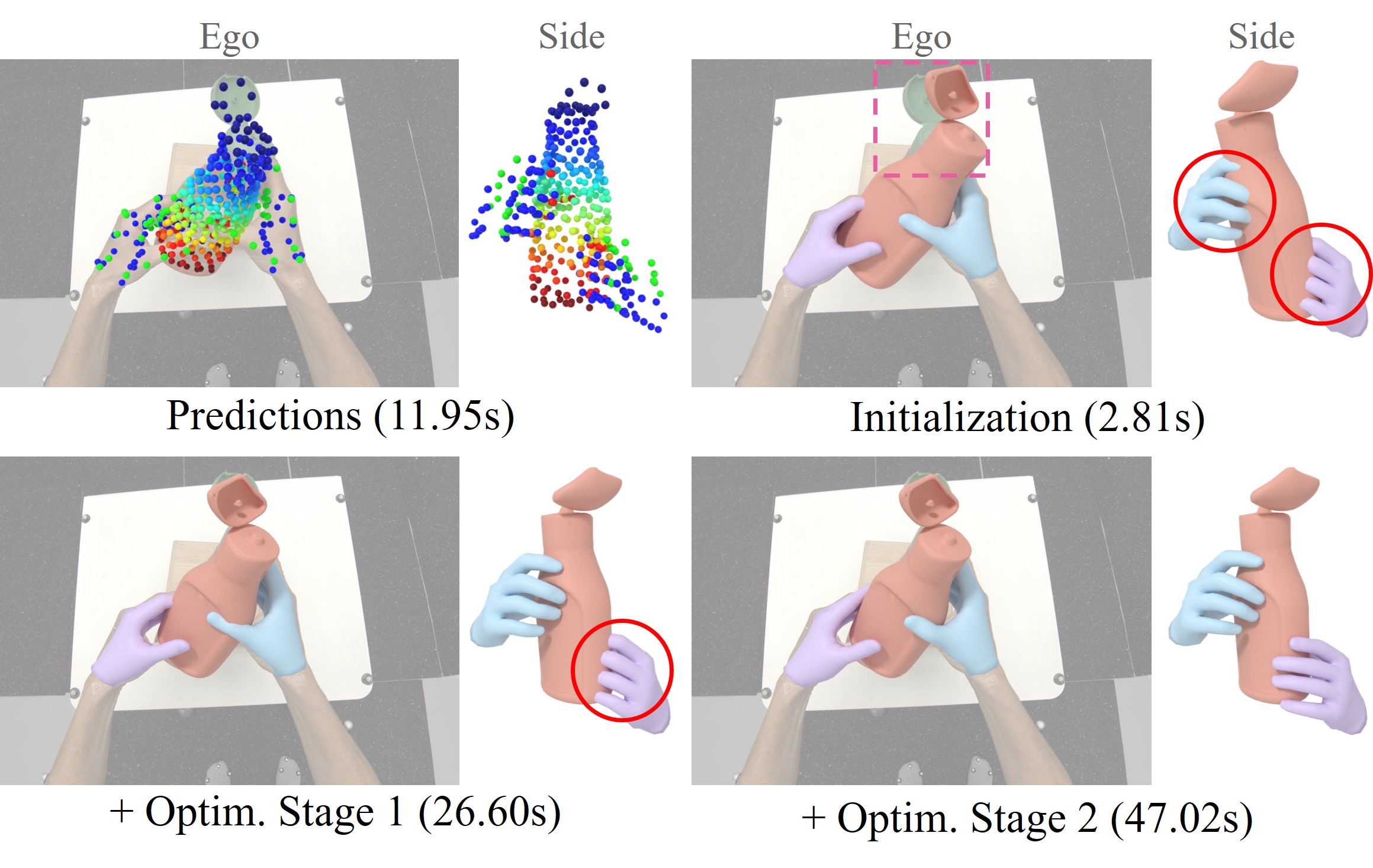}
    \vspace{-0.2in}
    \caption{Visualization of \methodName{}'s different stages. Per-stage times are measured on the 160-frame clip shown in the figure.}
    \vspace{-0.1in}
	\label{fig:comp_stage}
\end{figure}

\noindent\textbf{Optimization.}
\Cref{fig:comp_stage} visualizes each stage of \methodName{} and its runtime. The predicted landmarks and completed object points align well with the image, thus providing good hand and object initializations.
Then, the first optimization stage corrects small object pose errors and the second stage improves hand-object contact and reduces penetration, which agrees with the HOD and Pen.\ scores in \cref{tab:comparison}.

%% file: sec/5_conclusion.tex
\section{Conclusion}
\label{sec:conclusion}

We have presented \methodName{}, which reconstructs world-space 3D hand-object interaction from monocular egocentric videos. Instead of aligning hands and objects with 2D image evidence through heavy optimization, \methodName{} grounds HOI reconstruction in world-space hand and object geometry. From the points observed in each frame, the \methodName{} model predicts hand landmarks and topology-consistent object completions, yielding 6-DoF object poses in closed form. Trained on \datasetName{} and real data, the model provides an initialization accurate enough for lightweight optimization. In zero-shot evaluation on ARCTIC and HO-Cap, \methodName{} achieves state-of-the-art object pose and world-space hand accuracy while being more than an order of magnitude faster than optimization-based pipelines.

%% file: sec/6_acknowledgments.tex
\section*{Acknowledgments}

\begingroup
\interlinepenalty=10000 %
This work was supported by the Ant Group Research Intern Program, the NSFC (No.~62671297, No.~U25B2046), and the ``111~Center'' (No.~B26023).

\endgroup

%% file: sec/X_supp.tex
\clearpage
\maketitlesupplementary

\setcounter{section}{0}
\renewcommand{\thesection}{\Alph{section}}
\renewcommand{\theHsection}{supp.\Alph{section}}
\setcounter{equation}{0}
\renewcommand{\theequation}{S\arabic{equation}}
\renewcommand{\theHequation}{supp.\arabic{equation}}
\setcounter{table}{0}
\renewcommand{\thetable}{S\arabic{table}}
\renewcommand{\theHtable}{supp.\arabic{table}}
\setcounter{figure}{0}
\renewcommand{\thefigure}{S\arabic{figure}}
\renewcommand{\theHfigure}{supp.\arabic{figure}}

This supplementary material first describes the curation pipeline of \datasetName{} (\cref{sec:supp_data}), the optimization stages of \methodName{} (\cref{sec:supp_opt}), and further implementation details (\cref{sec:supp_impl}). Then, it presents the implementation of the baselines (\cref{sec:supp_baselines}), the evaluation protocols (\cref{sec:supp_metrics}), and additional experimental results (\cref{sec:add_results}). Finally, it discusses the limitations of \methodName{} and future work (\cref{sec:limitation}).

\input{sec/supp/1_dataset}
\input{sec/supp/2_optimization}
\input{sec/supp/3_impl_details}
\input{sec/supp/4_baselines}
\input{sec/supp/5_eval_protocol}
\input{sec/supp/6_add_exps}
\input{sec/supp/7_limitations}

%% file: sec/supp/1_dataset.tex
\section{\datasetName{} Curation Pipeline}
\label{sec:supp_data}

\begin{figure*}[!t]
	\centering
	\includegraphics[width=\textwidth]{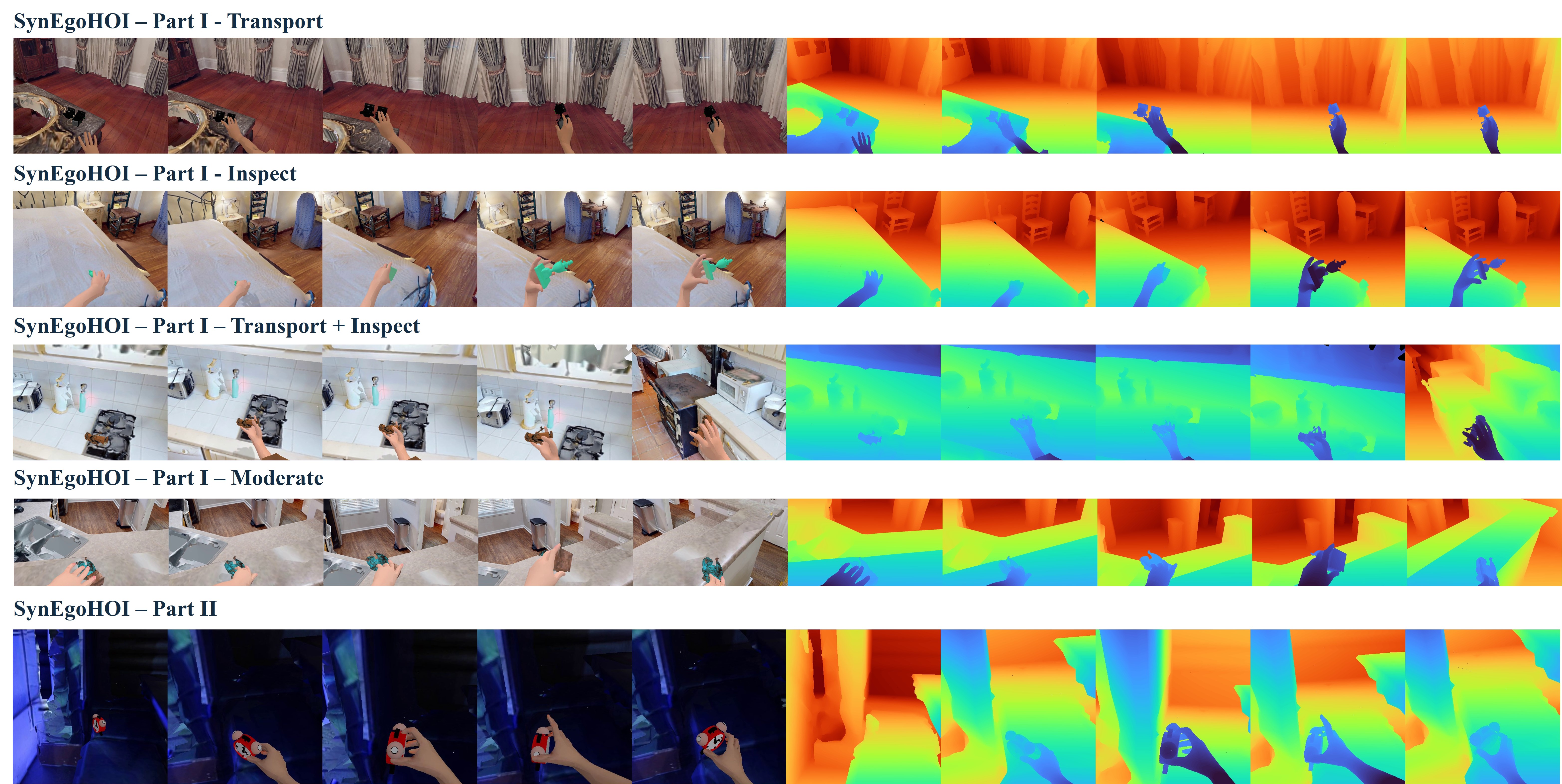}
    \caption{Samples of the \datasetName{} dataset. Each row shows five equally spaced frames in the clip and their corresponding depth. From the top row to the bottom, we show \datasetName{} from ForeHOI~\cite{forehoi} (Part I) under different motion augmentations and \datasetName{} from GRAB~\cite{grab} (Part II).}
	\label{fig:dataset_preview}
\end{figure*}

\datasetName{} is built from two sources.
GRAB~\cite{grab} provides motion-captured SMPL-X~\cite{smplx} bodies interacting with 51 objects in 1,334 sequences.
ForeHOI~\cite{forehoi} provides about 20K sequences synthesized by GraspXL~\cite{graspxl}, in which a right MANO~\cite{mano} hand grasps one of 5K Objaverse~\cite{objaverse} objects. We first mirror half of the ForeHOI sequences into left-hand interactions.
We then add SMPL-X arms to the ForeHOI sequences and augment their motion. The sequences from both sources then go through the same texturing, scene placement, camera synthesis, and rendering steps.

\noindent\textbf{Arm Synthesis.}
ForeHOI provides only MANO hands. We take the forearm and upper arm from a neutral SMPL-X~\cite{smplx} mesh, keep the bone lengths fixed and the elbow straight, and stitch the arm to the MANO wrist following EVA-Tracker~\cite{eva_tracker}. In each frame, the arm direction from wrist to shoulder is initialized as the palm direction, defined as the vector from the MCP joint to the wrist. To keep the arm from penetrating the support surface, a downward-pointing direction is raised to the horizontal. To keep the shoulder out of the egocentric view, the elevation angle is then averaged with 20$^\circ$ and clamped to at most 40$^\circ$. We further perturb the direction with temporally smooth noise within a 30$^\circ$ cone, rejecting perturbations that make the arm point downward or deviate from the palm direction by more than 75$^\circ$. Finally, we apply temporal Gaussian smoothing to the resulting shoulder positions and re-orient the arm along the smoothed wrist-to-shoulder directions. The head is approximated at the mean shoulder position of the sequence plus the shoulder-to-head offset of the neutral SMPL-X mesh, which anchors the egocentric camera.

\noindent\textbf{Motion Augmentation.}
We define the grasp frame of a ForeHOI sequence as the first of five consecutive frames in which MANO vertices lie within 5\,mm of the object surface.
Frames before the grasp are kept unchanged.
From the grasp onward, the MANO articulation and the relative hand-object pose are frozen, and the hand and object move rigidly together with the arm stitched in the aforementioned way.
Each sequence is assigned one of the following four motion styles with fixed probabilities.
\begin{itemize}
\item \emph{Transport} (35\%), which carries the object by at least 0.6\,m.

\item \emph{Inspect} (35\%), which turns a hidden face of the object toward the eyes, rotating the object by 135$^\circ$ to 180$^\circ$.

\item \emph{Transport + Inspect} (15\%), which combines both of the two above.

\item \emph{Moderate} (15\%), in which the object undergoes moderate random translation and rotation.
\end{itemize}

\noindent\textbf{Texturing.} We keep hands, forearms, and upper arms in the texturing process, excluding other body parts.
MatLat~\cite{matlat} textures the hand-arm mesh and the object mesh once per sequence in a canonical pose, and the textures are transferred to all frames through fixed vertex correspondences.
The prompts for the hand-arm mesh are drawn from 24 skin descriptions written by an LLM~\cite{deepseek}.
For both ForeHOI and GRAB objects, the multi-modal LLM~\cite{deepseek} describes each object from renderings of its untextured mesh. The same LLM is then used to rewrite this description for every sequence that uses the object, preserving its category and structure while changing its colors, materials, and patterns.

\noindent\textbf{Scene Placement.}
Following EgoInteract~\cite{egointeract}, we detect support surfaces in HM3D~\cite{hm3d} scans.
Mesh faces with an upward normal that have a tilt below 12$^\circ$ are clustered by 3D connectivity.
We keep the near-flat clusters that cover at least $0.08\,\text{m}^2$, lie 0.40 to 1.25\,m above the floor, and have sufficient vertical clearance.
Each sequence is placed so that the lowest point of its hand and object rests on the surface.
A placement is rejected if the hand, arm, or object collides with other scene geometry or the line from the camera to the object is occluded.
Rejected placements are resampled on the same surface first, and then on other surfaces and scenes.

\noindent\textbf{Egocentric Camera.}
The resolution of each sequence is drawn from presets with aspect ratios of 4:3, 16:9, 1:1, 3:2, and 16:10, ranging from $512\times512$ to $960\times720$.
The vertical field of view of the camera ranges from 42$^\circ$ to 55$^\circ$ for ForeHOI and from 33$^\circ$ to 52$^\circ$ for GRAB.
The principal point is jittered by $\pm2\%$.
The camera is placed at the SMPL-X head and aimed at the object with random downward pitch and yaw offsets.
During object motion, the gaze follows the object trajectory.
Then, we add smooth noise that imitates head motion, with horizontal translations of 0.7 to 2.2\,cm, vertical translations of 0.4 to 1.2\,cm, and rotations of 0.5$^\circ$ to 3.6$^\circ$.
In this process, the object must stay in view in every frame, with at least 70\% of it visible in at least 97\% of the frames, and the distance between the camera and the object must stay between 0.35 and 1.45\,m. The egocentric camera will be resampled if these requirements are not satisfied.

\noindent\textbf{Rendering.}
A sequence is resampled at most 5 times in scene placement or egocentric camera setup. A total of 17,316 sequences from ForeHOI and 1,278 sequences from GRAB survived the rejection rules, resulting in a total of 18,594 sequences in \datasetName{}.
For these sequences, the HM3D scene is rasterized without shading as its textures already contain baked lighting.
The hand, arm, and object are shaded in linear color space under world-fixed key and fill lights, whose luminance and tint are matched to the visible scene, and they cast soft shadows onto the scene.
For every frame, we render the RGB image, metric depth, and hand and object masks, and we export the camera parameters, the camera-space MANO parameters, and the object pose. We show some data samples in \cref{fig:dataset_preview}.

%% file: sec/supp/2_optimization.tex
\section{Optimization Details}
\label{sec:supp_opt}

\begin{table}[t!]
\centering
\caption{MANO vertex indices of the 80 landmarks of each hand. The 52 landmarks on the palmar side are contact-eligible, and the 28 landmarks on the dorsal side are non-contact-eligible.}
\label{tab:mano_landmarks}
\footnotesize
\setlength{\tabcolsep}{2.5pt}
\renewcommand{\tabularxcolumn}[1]{m{#1}}
\begin{tabularx}{\columnwidth}{@{}l >{\raggedright\arraybackslash}X@{}}
\toprule
Contact eligibility & MANO vertex indices \\
\midrule
Eligible (52) &
573, 690, 350, 763, 462, 67, 770, 142, 271, 132, 2, 756, 754,
342, 238, 48, 454, 397, 358, 565, 507, 470, 682, 625, 582, 681,
683, 614, 581, 607, 564, 566, 469, 496, 489, 357, 453, 455, 386,
379, 171, 194, 47, 341, 343, 774, 98, 130, 109, 113, 60, 34 \\
\midrule
Non-eligible (28) &
727, 708, 253, 88, 193, 209, 84, 144, 212, 311, 283, 423, 405,
388, 534, 516, 498, 654, 635, 589, 220, 290, 202, 22, 158, 229,
80, 200 \\
\bottomrule
\end{tabularx}
\end{table}

\noindent\textbf{Initialization.}
To initialize the object pose, we render the SAM 3D mesh at its predicted first-frame pose and pair the rendered mesh with the observed object points at the same pixels inside the object mask.
We fit the scale and translation to these pairs by least squares with the rotation fixed.
The object poses of later frames then follow from index-to-index Kabsch alignment of the completed points.
Let $\mathcal{P}_t=\{\mathbf{p}_t^k\}_{k=1}^{K}$ denote the $K=256$ completed points in frame $t$, $\boldsymbol{\mu}_t$ their centroid, and $\tilde{\mathbf{p}}_t^k=\mathbf{p}_t^k-\boldsymbol{\mu}_t$. Kabsch computes the rigid motion from frame 1 to frame $t$ as
\begin{equation}
\begin{aligned}
\hat{\mathbf{R}}_t&=\operatorname*{arg\,min}_{\mathbf{R}\in\mathrm{SO}(3)}\sum_{k=1}^{K}\big\|\mathbf{R}\,\tilde{\mathbf{p}}_1^k-\tilde{\mathbf{p}}_t^k\big\|^2=\mathbf{V}_t\mathbf{D}_t\mathbf{U}_t^{\top},\\
\hat{\mathbf{t}}_t&=\boldsymbol{\mu}_t-\hat{\mathbf{R}}_t\boldsymbol{\mu}_1,
\end{aligned}
\label{eq:supp_kabsch}
\end{equation}
where $\mathbf{U}_t\boldsymbol{\Sigma}_t\mathbf{V}_t^{\top}$ is the singular value decomposition of $\sum_{k=1}^{K}\tilde{\mathbf{p}}_1^k(\tilde{\mathbf{p}}_t^k)^{\top}$, and $\mathbf{D}_t=\operatorname{diag}\big(1,1,\det(\mathbf{V}_t\mathbf{U}_t^{\top})\big)$ excludes reflections. Given the rotation $\mathbf{R}_1$ from SAM 3D and the scale $s$ and translation $\mathbf{t}_1$ fitted above, the object poses of later frames are $\mathbf{R}_t=\hat{\mathbf{R}}_t\mathbf{R}_1$ and $\mathbf{t}_t=\hat{\mathbf{R}}_t\mathbf{t}_1+\hat{\mathbf{t}}_t$.

The landmarks predicted by \methodName{} are vertices of the MANO template mesh.
The 80 landmarks for each hand are listed in \cref{tab:mano_landmarks}.
For all present hands, we fit MANOs to the landmarks by minimizing
\begin{equation}
\mathcal{L}_{\text{fit}}=\sum_{t=1}^{T}\Big(\sum_{j=1}^{80}\big\|\mathbf{v}_t^j-\boldsymbol{\ell}_t^j\big\|^2+\lambda_{\text{anat}}\mathcal{R}_{\text{anat}}(\boldsymbol{\theta}_t)\Big),
\label{eq:supp_mano_fit}
\end{equation}
where the variables are the MANO shape $\boldsymbol{\beta}$ and scale $s^h$, which are shared by both hands and all frames, and the finger articulation $\boldsymbol{\theta}_t$, wrist rotation $\mathbf{R}^h_t$, and translation $\mathbf{t}^h_t$ of every hand in every frame. The MANO vertex $\mathbf{v}_t^j$ posed by these parameters corresponds to the $j$-th landmark $\boldsymbol{\ell}_t^j$ predicted in frame $t$ (\cref{tab:mano_landmarks}). The prior $\mathcal{R}_{\text{anat}}$ penalizes anatomically implausible finger articulation with weight $\lambda_{\text{anat}}=1\times10^{-4}$. We solve \cref{eq:supp_mano_fit} with up to 60 Levenberg--Marquardt iterations.

\noindent\textbf{Object Optimization.}
The first stage optimizes the object only.
Let $\alpha_t$ be the soft silhouette of the object mesh $\mathcal{G}_t$ rendered in frame $t$, $\mathcal{M}_t$ the target mask, which is the object mask in this stage, and $\mathcal{U}_t$ the union of the hand and object masks.
The occlusion-aware silhouette loss penalizes rendered pixels $\mathbf{u}$ outside $\mathcal{U}_t$ and target pixels not covered by the rendering:
\begin{equation}
\mathcal{L}_{\text{sil}}=\mathbb{E}_t\frac{1}{|\mathcal{M}_t|}\Big(\sum_{\mathbf{u}\notin\mathcal{U}_t}\alpha_t(\mathbf{u})+\sum_{\mathbf{u}\in\mathcal{M}_t}\big(1-\alpha_t(\mathbf{u})\big)\Big).
\end{equation}
Object pixels occluded by the hands are thus neither required nor forbidden to be covered.
To exploit 3D evidence, two one-way Chamfer losses $\mathcal{L}_{\mathcal{O}}$ and $\mathcal{L}_{\mathcal{P}}$ pull the mesh surface toward the observed partial object points $\mathcal{O}_t$ and the completed object points $\mathcal{P}_t$, respectively, by applying a robust penalty to the point-to-surface distances $d(\cdot,\mathcal{G}_t)$.
Both losses provide rotation cues that silhouettes alone cannot resolve.
An acceleration loss $\mathcal{L}_{\text{acc}}$ on the object center and rotation keeps the trajectory smooth.
The full objective is
\begin{equation}
\mathcal{L}_{\text{obj}}=\mathcal{L}_{\text{sil}}+\mathcal{L}_{\mathcal{O}}+\mathcal{L}_{\mathcal{P}}+\mathcal{L}_{\text{acc}}.
\end{equation}
We first optimize the first-frame pose and the scale $s$, and then the 6-DoF poses of all frames with $s$ fixed.

\noindent\textbf{Hand Optimization.}
The second stage fixes the object as well as the MANO shape $\boldsymbol{\beta}$ and scale $s^h$. It optimizes the wrist rotation $\mathbf{R}^h_t$, finger articulation $\boldsymbol{\theta}_t$, and translation $\mathbf{t}^h_t$ of every present hand in every frame.
Since MANO does not model arms, the target mask $\mathcal{M}_t$ of $\mathcal{L}_{\text{sil}}$ in this stage is the hand mask intersected with the silhouette of the initial MANO fit, with the wrist region excluded, and $\alpha_t$ is the soft silhouette of the MANO meshes.
A one-way depth loss $\mathcal{L}_{\text{dep}}$ pulls points lifted from the predicted depth inside $\mathcal{M}_t$ toward the MANO surface.
Let $\mathcal{J}$ be the set of contact-eligible landmarks in \cref{tab:mano_landmarks}. For each landmark $j\in\mathcal{J}$ with MANO vertex $\mathbf{v}_t^j$ and contact probability $\pi_t^j$ in frame $t$, the contact loss is
\begin{equation}
\mathcal{L}_{\text{con}}=\mathbb{E}_{t,j\in\mathcal{J}}\,\pi_t^j\log\Big(1+\frac{[d(\mathbf{v}_t^j,\mathcal{G}_t)-\epsilon]_+}{\sigma}\Big),
\end{equation}
where $d$ is the point-to-surface distance as in \cref*{eq:comp} of the main paper, $[\cdot]_+=\max(\cdot,0)$, $\epsilon$ is the contact tolerance, and $\sigma$ is a length scale.
This loss pulls likely in-contact landmarks to within $\epsilon$ of the object surface, while the logarithm limits the influence of wrongly predicted contacts.
The penetration loss acts in both directions:
\begin{equation}
\begin{aligned}
\mathcal{L}_{\text{pen}}=\;&\mathbb{E}_{t,\mathbf{v}\in\mathcal{V}_t}\big[-\phi_{\mathcal{G}_t}(\mathbf{v})/\eta\big]_+^2\\
&+\mathbb{E}_{t,\mathbf{g}\in\mathcal{G}_t}\big[-\phi_{\mathcal{H}_t}(\mathbf{g})/\eta\big]_+^2,
\end{aligned}
\end{equation}
where $\phi_{\mathcal{G}_t}$ and $\phi_{\mathcal{H}_t}$ are the signed distances to the object mesh $\mathcal{G}_t$ and to the closed MANO mesh $\mathcal{H}_t$, both negative inside, $\mathcal{V}_t$ is the set of MANO vertices, $\mathbf{g}$ denotes points sampled on the surface of $\mathcal{G}_t$, and $\eta$ is a length scale.
The full objective is
\begin{equation}
\mathcal{L}_{\text{hand}}=\mathcal{L}_{\text{sil}}+\mathcal{L}_{\text{dep}}+0.5\,\mathcal{L}_{\text{con}}+4\,\mathcal{L}_{\text{pen}}+\mathcal{L}_{\text{reg}},
\end{equation}
where $\mathcal{L}_{\text{reg}}$ keeps the landmarks and poses close to the initial fit, imposes soft anatomical limits on finger flexion, spread, and twist, and smooths the pose corrections over time.

The contact probabilities $\pi_t^j$ are initialized with the predicted in-contact probabilities and updated in alternation with the MANO parameters.
With the hands fixed, the probabilities $\pi_t^j$ are updated by minimizing $\mathcal{L}_{\text{con}}$ together with a confidence-weighted KL divergence to the predicted probabilities, a temporal smoothness term, and a weak term that raises the probabilities of landmarks already touching the object.

%% file: sec/supp/3_impl_details.tex
\section{Implementation Details of \methodName{}}
\label{sec:supp_impl}

\begin{table}[t]
\centering
\caption{Training losses of the \methodName{} model and their weights. Equation numbers refer to the main paper.}
\label{tab:supp_weights}
\footnotesize
\setlength{\tabcolsep}{3pt}
\begin{tabularx}{\columnwidth}{@{}lXc@{}}
\toprule
Group & Term & Weight \\
\midrule
\multirow{5}{*}{Object} & Completion $\mathcal{L}_{\text{comp}}$ (\cref*{eq:comp}) & 1 \\
& Alignment $\mathcal{L}_{\text{align}}$ (\cref*{eq:align}) & 0.1 \\
& Topology $\mathcal{L}_{\text{topo}}$ (\cref*{eq:topo}) & 0.1 \\
& Pose $\mathcal{L}_{\text{pose}}$ (\cref*{eq:pose}) & 2 \\
& Separation & 0.01 \\
\midrule
\multirow{6}{*}{Hand} & Landmark L1 & 1 \\
& Relative landmark L1 & 2 \\
& Landmark state (focal) & 1 \\
& Visible landmarks to observed hand points & 1 \\
& In-contact landmarks to completed points & 1 \\
& Clearance of non-contact landmarks & 1 \\
\midrule
\multirow{4}{*}{Geometry} & Camera & 5 \\
& Depth & 1 \\
& Depth gradient & 0.2 \\
& Point map & 0.5 \\
\bottomrule
\end{tabularx}
\end{table}

\noindent\textbf{Training Data.}
We use the entire \datasetName{} dataset to train the \methodName{} model.
The real datasets, however, are divided into training and test splits.
HOI4D~\cite{hoi4d} contains many articulated objects.
We treat the object in a clip as rigid if its articulation changes by at most 3$^\circ$.
We then assign 70\% of the clips to the training set.
In the remaining 30\%, half contain object instances seen during training and the other half contain unseen ones.
For H2O~\cite{h2o}, we follow the official split and use the videos of the first three subjects for training.
All TACO~\cite{taco} clips contain a left-hand object and a right-hand object.
Since the \methodName{} model predicts both hands but completes only one object, we treat each TACO video as two samples, one for each object.
We then follow the official split of TACO.
During training, clips are sampled from the GRAB-based and ForeHOI-based sequences of \datasetName{}, HOI4D, H2O, and TACO with probabilities of 20\%, 30\%, 22\%, 8\%, and 20\%, respectively.
We randomly sample training clips of 2 to 24 frames, which are consecutive or sampled with a stride of 2 or 3.

\noindent\textbf{Losses.}
The weights of losses used to train the \methodName{} model are listed in \cref{tab:supp_weights}.
Beyond the losses described in the main paper, a separation loss penalizes completed points whose nearest neighbors lie within a small radius, which prevents the points from collapsing onto each other.
The relative landmark loss applies an L1 loss to the offset from each landmark to every visible landmark, with a stop-gradient on the visible landmark, which supervises the hand structure relative to its observed part.
The clearance loss is a hinge loss that keeps each landmark whose GT distance to the object exceeds the 5\,mm contact threshold at least that far from the completed points. For fine-tuning VGGT-$\Omega$, we reproduced the training protocol reported in its paper, including a camera loss, a depth loss, a depth gradient loss, and a point map loss.
For training, we use AdamW with learning rates of $2\times10^{-4}$ for the HOI transformer and $2\times10^{-5}$ for \mbox{VGGT-$\Omega$}.

\noindent\textbf{Model Configuration.}
The HOI transformer has a channel dimension of 512 and 8 attention heads.
Features of hand-object tokens are sampled from layers 4, 11, 17, and 23 of the VGGT-$\Omega$ aggregator.
The DINO~\cite{dino} features are extracted from $224\times224$ crops around the object and each hand, which are taken from the native-resolution frames and encoded by the frozen DINO encoder of VGGT-$\Omega$.

%% file: sec/supp/4_baselines.tex
\section{Implementation of Baselines}
\label{sec:supp_baselines}

\noindent\textbf{OpenD4RT, V-DPM, and 4RC.}
We run OpenD4RT (an open-source reimplementation of D4RT~\cite{d4rt}), V-DPM~\cite{vdpm}, and 4RC~\cite{4rc} with their released weights, using their own predicted cameras and depth.
All three methods predict the 3D position of a pixel at any other time in the coordinate system of the first camera.
For the first frame, we query its object pixels at all other frames, and fit a rigid transform between the two point sets with Kabsch, which gives the object motion relative to the first frame. Empirically, propagating object poses sequentially between neighboring frames yields no meaningful improvement over this first-frame-based approach.

\noindent\textbf{SM4RT.}
SM4RT~\cite{sm4rt} represents scene motion with rigid motion bases blended by per-pixel weights.
We move the first-frame object points with their blended motions and fit a rigid transform for every frame with Kabsch.

\begin{figure*}[!t]
	\centering
	\includegraphics[width=\textwidth]{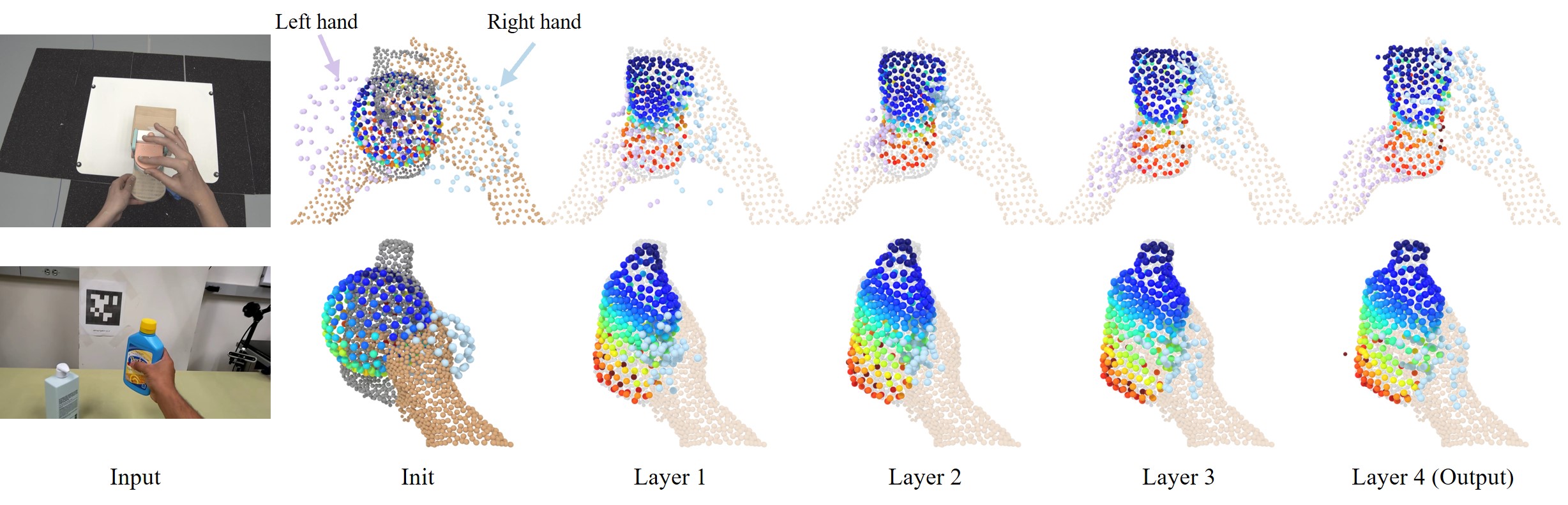}
    \caption{Initialization, intermediate results, and final outputs of the HOI transformer in the \methodName{} model. In the second row, the left-hand landmarks are also initialized and updated but are omitted for clarity.}
	\label{fig:updates}
\end{figure*}

\noindent\textbf{ProxyPose.}
ProxyPose~\cite{proxypose} processes fixed 49-frame windows, so we divide a video into windows that overlap by one frame.
Each window starts with a new query point inside the object mask of its first frame, away from the hands, and a new proxy cube.
The relative object motion predicted within a window is composed with the object pose at its first frame, which is the last pose of the previous window.
The metric scale of each window comes from the depth at its query point.
In the first window, this depth is rendered from the GT object mesh at the GT first-frame pose.
In later windows, it is rendered from the mesh at the accumulated predicted pose.

\noindent\textbf{HOPformer.}
HOPformer~\cite{epic_contact} predicts camera-space MANO parameters and object poses from a single frame.
We use its released ARCTIC checkpoint, crop the hands with the GT 2D joints as in its official evaluation, and lift the predictions to world space with the cameras estimated by \methodName{}. We find that using its EPIC-Contact checkpoint does not yield improvements on HO-Cap.
On both ARCTIC and HO-Cap, the GT object mesh is provided to HOPformer.

HO-Cap objects are not in the object pool of HOPformer.
We assume that its predicted poses for the same object share the same underlying canonical pose, which is likely to be different from that of the HO-Cap object mesh.
We align the two canonical poses using the first video frame.
Given the predicted first-frame pose $(\mathbf{R}_1,\mathbf{t}_1)$ and the GT pose $(\mathbf{R}^{\text{gt}}_1,\mathbf{t}^{\text{gt}}_1)$, we compute the rigid transform $(\mathbf{R}_{\text{calib}},\mathbf{t}_{\text{calib}})$ that satisfies $\mathbf{R}^{\text{gt}}_1=\mathbf{R}_1\mathbf{R}_{\text{calib}}$ and $\mathbf{t}^{\text{gt}}_1=\mathbf{R}_1\mathbf{t}_{\text{calib}}+\mathbf{t}_1$.
The same transformation is applied to the prediction $(\mathbf{R}_t,\mathbf{t}_t)$ of every frame $t$.
The first frame thus receives the exact GT pose, while the predicted relative motion remains unchanged.

\noindent\textbf{Agentic Pipeline.}
We additionally include an agentic pipeline in the qualitative comparison, in which GPT-6.2 Astra runs in Codex with high reasoning effort.
The agent is prompted to reconstruct the MANO hands, object poses, and camera poses from an egocentric RGB video, given the hand masks, the object masks, and the object mesh generated by SAM 3D.
We also provide the agent with ready-to-use environments of the MANO estimators WiLoR~\cite{wilor}, HaMeR~\cite{hamer}, and Dyn-HaMR~\cite{dyn_hamr}, as well as \mbox{VGGT-$\Omega$}~\cite{vggt_omega} and ProxyPose~\cite{proxypose}.
The agent may use other models on its own but is not allowed to run existing end-to-end HOI reconstruction pipelines.

\noindent\textbf{Other Methods.}
AGILE~\cite{agile}, GraG~\cite{grag}, CHOIR~\cite{choir}, HaWoR~\cite{hawor}, Dyn-HaMR~\cite{dyn_hamr}, MINT~\cite{mint}, and VGGT-$\Omega$~\cite{vggt_omega} are run with their original pipelines, except that AGILE uses objects generated by SAM 3D and cameras estimated by \methodName{}.

%% file: sec/supp/5_eval_protocol.tex
\section{Evaluation Protocols}
\label{sec:supp_metrics}

\begin{table*}[t!]
\centering
\caption{Quantitative comparison of object pose tracking, MANO estimation, and hand-object interaction on HOI4D, H2O, and TACO.
We compare with object pose trackers (first block) and HOI reconstruction methods (second block). ARE is in degrees. ATE, MPJPE, and HOD are in mm. Pen.\ is in \%. $^{\ddagger}$Fine-tuned with the same training data as \methodName{}. \methodName{} w/o opt.\ uses Kabsch object poses and MANO fitted to the predicted landmarks. \colorbox{bestblue}{Best} and \colorbox{secondblue}{second-best} are highlighted.}
\label{tab:comparison_real}
\scriptsize
\setlength{\tabcolsep}{1.5pt}
\setlength{\fboxsep}{1pt}
\begin{tabularx}{\textwidth}{@{}l*{3}{*{2}{>{\centering\arraybackslash}X}c*{2}{>{\centering\arraybackslash}X}}@{}}
\toprule
\multirow{2}{*}{Method}
& \multicolumn{5}{c}{HOI4D}
& \multicolumn{5}{c}{H2O}
& \multicolumn{5}{c}{TACO} \\
\cmidrule(lr){2-6}\cmidrule(lr){7-11}\cmidrule(lr){12-16}
& ARE$\downarrow$ & ATE$\downarrow$ & MPJPE$\downarrow$ & HOD$\downarrow$ & Pen.$\downarrow$
& ARE$\downarrow$ & ATE$\downarrow$ & MPJPE$\downarrow$ & HOD$\downarrow$ & Pen.$\downarrow$
& ARE$\downarrow$ & ATE$\downarrow$ & MPJPE$\downarrow$ & HOD$\downarrow$ & Pen.$\downarrow$ \\
\midrule

V-DPM~\cite{vdpm}
& 60.16 & 391.83 & -- & -- & --
& 23.93 & 54.12 & -- & -- & --
& 17.43 & 43.90 & -- & -- & -- \\

SM4RT~\cite{sm4rt}
& 34.52 & 431.61 & -- & -- & --
& 29.61 & 77.96 & -- & -- & --
& 25.22 & 116.57 & -- & -- & -- \\

4RC~\cite{4rc}
& 41.41 & 381.45 & -- & -- & --
& 24.03 & 52.01 & -- & -- & --
& 22.59 & 59.86 & -- & -- & -- \\

4RC$^{\ddagger}$~\cite{4rc}
& 22.34 & 65.95 & -- & -- & --
& 24.33 & 42.57 & -- & -- & --
& 14.84 & 28.08 & -- & -- & -- \\

\midrule

GraG~\cite{grag}
& 45.81 & 152.24 & -- & -- & --
& 73.71 & 59.16 & -- & -- & --
& 35.54 & 96.79 & -- & -- & -- \\

CHOIR~\cite{choir}
& 19.52 & 89.32 & 23.81 & 5.99 & \secondscore{5.38}
& 43.75 & 69.97 & \bestscore{19.64} & \bestscore{0.50} & \secondscore{6.81}
& 25.92 & 67.96 & 50.59 & \secondscore{0.43} & \secondscore{3.01} \\

\midrule

\textbf{\methodName{} w/o opt.}
& \bestscore{9.51} & \secondscore{34.56} & \bestscore{14.68} & \secondscore{0.88} & 8.20
& \secondscore{13.58} & \secondscore{20.69} & \secondscore{21.64} & 1.89 & 7.73
& \secondscore{10.92} & \bestscore{20.24} & \bestscore{15.54} & 0.49 & 4.52 \\

\textbf{\methodName{}}
& \secondscore{11.54} & \bestscore{34.41} & \secondscore{16.57} & \bestscore{0.35} & \bestscore{2.99}
& \bestscore{12.78} & \bestscore{17.88} & 22.23 & \secondscore{0.69} & \bestscore{3.09}
& \bestscore{9.91} & \secondscore{21.26} & \secondscore{16.52} & \bestscore{0.38} & \bestscore{2.77} \\

\bottomrule
\end{tabularx}
\end{table*}

\noindent\textbf{Object Alignment for ATE.}
Predicted object poses are brought into the GT world frame without trajectory alignment.
We identify the first predicted camera with the first GT camera, which fixes the world rotation and translation.
To estimate a scale factor, we render the GT object mesh at its first-frame GT pose to obtain a GT depth map. The scale factor is computed as the median ratio between this GT depth and the predicted depth over visible object pixels not covered by the hands, and is used to rescale the predicted scene about the first camera.
HOPformer's predicted depth is rendered from its predicted object template at the first frame.
For all methods, we move the GT first-frame object by each method's predicted rigid motion relative to the first frame and measure ATE at the GT object center.

\noindent\textbf{Hand Alignment for W-MPJPE.}
Following HaWoR~\cite{hawor}, we fit a single similarity transform to the world-space joints of both hands in the first two frames and apply it to the entire video without further alignment.

\noindent\textbf{HOD and Pen.}
Following CHOIR~\cite{choir}, both metrics are evaluated on the frames in which at least one GT MANO vertex lies within 5\,mm of the GT object surface.
HOD is the minimum distance between the predicted hand vertices and the predicted object surface, and is zero if the hand crosses that surface.
Pen.\ is the percentage of hand vertices inside the object. Both metrics are averaged over the evaluated frames of each clip and then over clips.

%% file: sec/supp/6_add_exps.tex
\section{Additional Experiments}
\label{sec:add_results}

\noindent\textbf{Intermediate Outputs.}
\Cref{fig:updates} visualizes how the object completions are initialized on a sphere and the landmarks on two side-by-side spheres.
It also shows the updates of these points after each decoder layer of the HOI transformer.
After the first decoder layer, the object points are already close to the observed object geometry.
Subsequent layers gradually deform the completed shape to align it more closely with the observed geometry.
The landmarks converge more slowly and largely match the hand shape only after Layers 3 and 4.

\begin{figure*}[!t]
	\centering
	\includegraphics[width=0.985\textwidth]{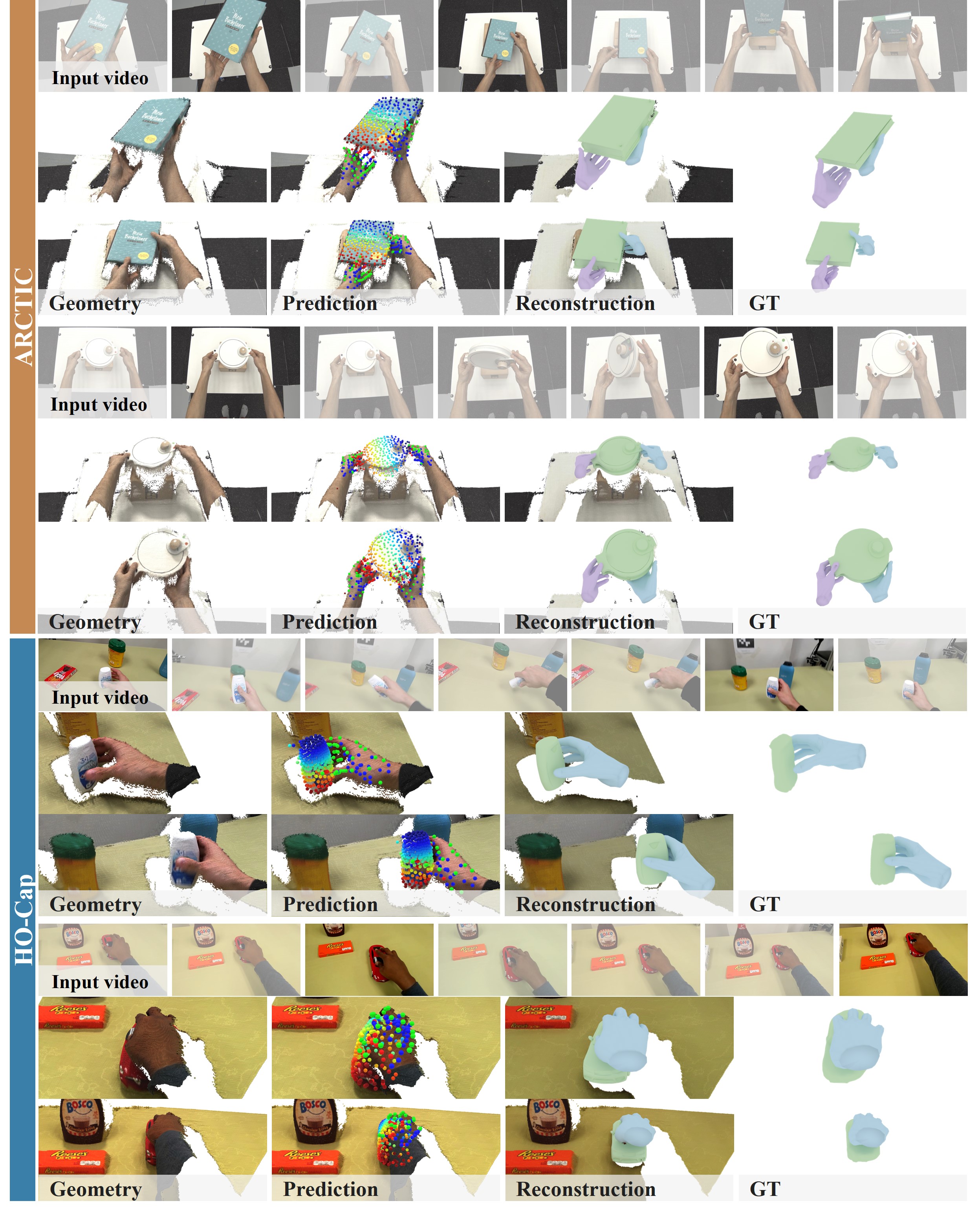}
    \caption{World-space HOI reconstruction results of \methodName{}. From left to right, we show the predicted geometry of \methodName{} (fine-tuned \mbox{VGGT-$\Omega$}), the predicted landmarks and completed object points, the reconstruction of the full pipeline, and the corresponding GT.}
	\label{fig:world_space_results}
\end{figure*}

\noindent\textbf{World-space HOI Reconstruction.}
\Cref{fig:world_space_results} shows world-space HOI reconstruction results of \methodName{}.
Since \methodName{} grounds HOI reconstruction in the observed geometry, the predicted landmarks and completed object points align well with the hand and object depth, and so do the reconstructed MANO hands and object meshes.

\begin{figure*}[!t]
	\centering
	\includegraphics[width=\textwidth]{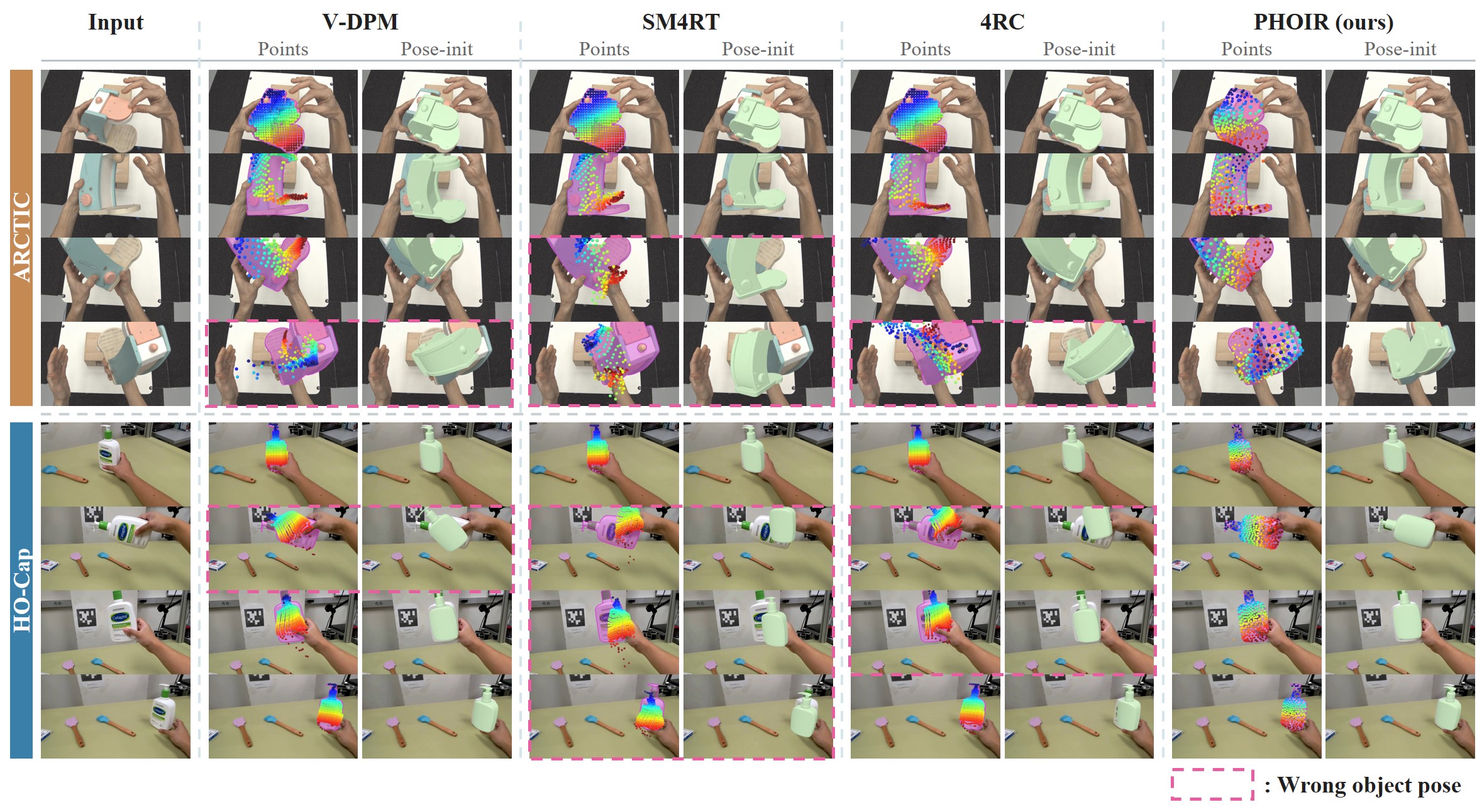}
    \caption{Qualitative comparison with 4D reconstruction methods. For each method, we show the points used to track the object (Points) and the object pose fitted to them (Pose-init). Each clip is shown with four frames in consecutive rows. Results of \methodName{} are shown \textbf{without} optimization. Dashed boxes mark wrong object poses. Objects are highlighted with pink masks.}
	\label{fig:comp_4d_recon}
\end{figure*}

\noindent\textbf{Comparison with 4D Reconstruction Methods.}
In \cref{fig:comp_4d_recon}, we compare point prediction and the resulting object pose initialization with 4D reconstruction methods V-DPM~\cite{vdpm}, SM4RT~\cite{sm4rt}, and 4RC~\cite{4rc}.
For the baselines, the object points are the first-frame object pixels displaced into the visualized frames and projected with the predicted cameras.
As shown in the figure, the displaced source-frame points fail to match the object geometry observed in many target frames.
In such cases, the object pose fitted to the two point sets deviates severely from the actual pose.
By contrast, the points predicted by \methodName{} are grounded in the observed geometry, so they align well with the object silhouettes when projected and provide good object pose initializations.

\begin{figure*}[!t]
	\centering
	\includegraphics[width=\textwidth]{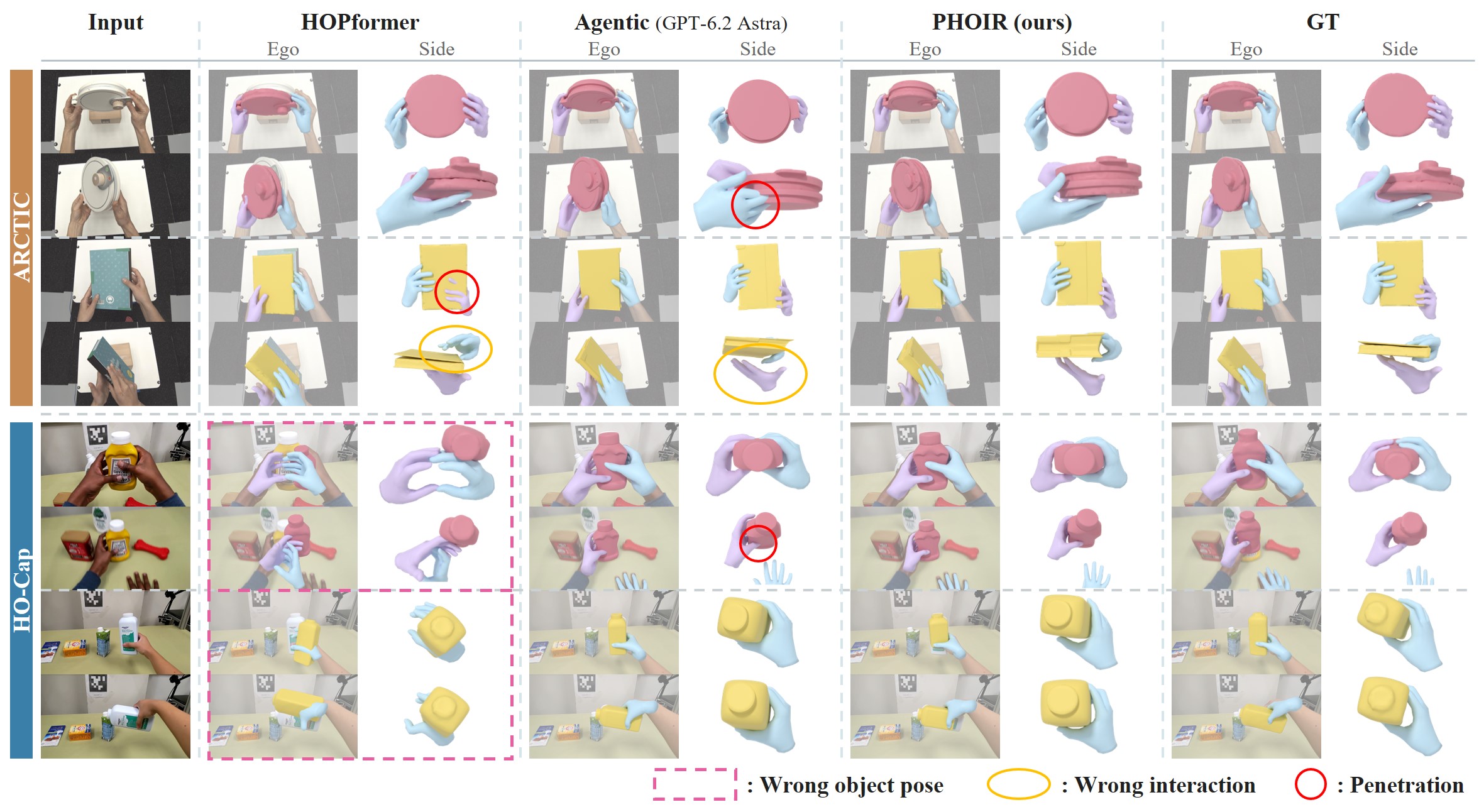}
    \caption{Qualitative comparison with HOPformer~\cite{epic_contact} and an agentic pipeline.}
	\label{fig:comp_hopformer}
\end{figure*}

\noindent\textbf{Comparison with HOPformer and the Agentic Pipeline.}
In \cref{fig:comp_hopformer}, we compare \methodName{} with HOPformer~\cite{epic_contact} and the agentic pipeline described in \cref{sec:supp_baselines}.
As discussed in \cref*{sec:comparison} of the main paper, HOPformer is trained on ARCTIC, so it performs well on ARCTIC but degrades on HO-Cap.
\Cref{fig:comp_hopformer} further shows that its feed-forward parametric predictions do not account for hand-object contact and penetration.
In the notebook clip of ARCTIC, for example, a hand penetrates the book in one frame, and a grasping hand floats above it in the other.

In all four runs, the agent chose WiLoR~\cite{wilor} for MANO estimation and \mbox{VGGT-$\Omega$} for predicting the camera parameters of keyframes.
It then interpolated the camera poses linearly and refined them with bundle adjustment, excluding the moving hands and object.
For the object, the agent consistently tracked features with optical flow and solved the poses with Perspective-n-Point (PnP).
In the notebook clip of ARCTIC, the agent annotated the corners of the notebook by itself for tracking.
The agent spent 16, 32, 19, and 15\,min on the four clips from top to bottom in \cref{fig:comp_hopformer}, respectively.

Interestingly, in three of the four runs, the agent decided to adjust the per-axis size of the object generated by SAM 3D, a step that is included in neither recent HOI reconstruction methods nor \methodName{}.
As shown in \cref{fig:comp_hopformer}, it adjusted the thickness of the waffle iron and the notebook in ARCTIC, as well as the height of the white bottle in HO-Cap.
These adjustments indeed brought the generated meshes closer to the GT, so we kept them.
\methodName{}, on the other hand, remains robust even when the size of the generated object does not match the GT.
Refining the results of \methodName{} with an agent is an interesting direction but beyond the scope of this paper.

\noindent\textbf{Comparison on Additional Datasets.}
In \cref{tab:comparison_real}, we compare \methodName{} with representative baselines on HOI4D, H2O, and TACO.
As described in \cref{sec:supp_impl}, a test split of each dataset is held out from training.
Following the protocol used for ARCTIC and HO-Cap in the main paper, we sample test clips from the three datasets in which the GT object translation exceeds 100\,mm or the GT rotation exceeds 60$^\circ$.
On HOI4D, we sample 10 clips containing object instances seen during training and 10 clips containing unseen object instances.
Each HOI4D clip is 300 frames long and contains a rigid object.
On TACO, we sample 20 clips, half of which contain unseen object instances.
We evaluate on the right-hand object of each clip, and every clip has more than 100 frames.
We also sample 20 clips from H2O. Since H2O contains only 8 objects in total, all test objects are seen during training.
Every test clip has at least 461 frames.

\begin{figure*}[!t]
	\centering
	\includegraphics[width=\textwidth]{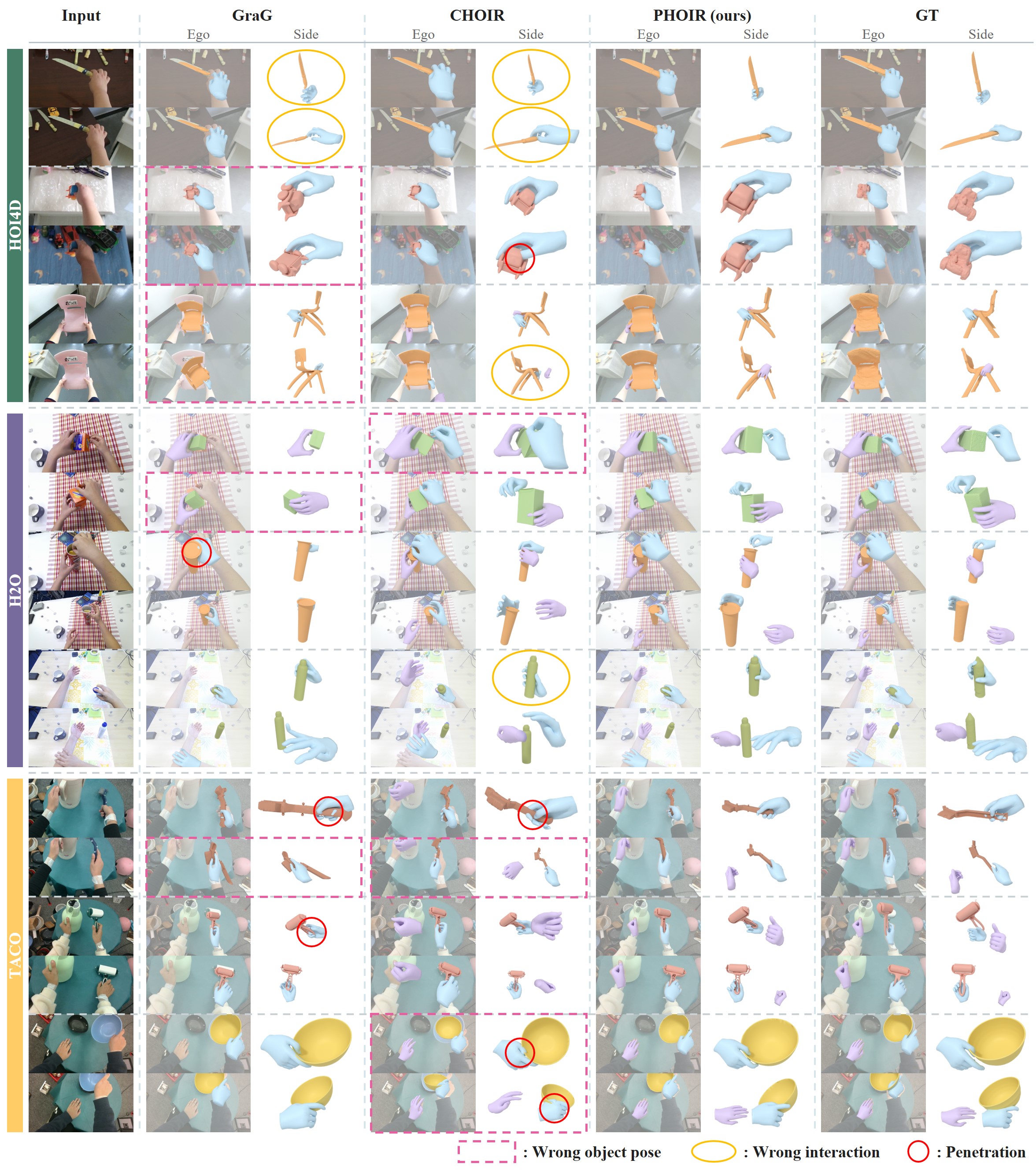}
    \caption{Qualitative comparison with optimization-based HOI reconstruction pipelines on HOI4D, H2O, and TACO.}
	\label{fig:comp_hoi4d}
\end{figure*}

As shown in \cref{tab:comparison_real}, \methodName{} performs strongly across all three test sets.
HOI4D contains large object translations, which 4D reconstruction methods fail to track reliably.
Consequently, they have large ATEs on HOI4D.
This is partly due to the domain gap, as these methods were not trained on egocentric HOI data.
After fine-tuning on \datasetName{} and the three real datasets, 4RC$^{\ddagger}$ improves markedly on HOI4D and TACO, yet still struggles to estimate object rotation, as reflected by its ARE.

\Cref{fig:comp_hoi4d} shows qualitative comparisons with GraG~\cite{grag} and CHOIR~\cite{choir}.
Although these test splits do not measure zero-shot generalization, they evaluate \methodName{} across a broader range of object categories and hand-object interactions.
\methodName{} performs well on both small and large objects, such as the knife and the chair in HOI4D.
It also remains stable when the hands release the object (the spray in H2O) or when the object moves partially out of the camera view (the brush and the bowl in TACO).

\begin{figure*}[!t]
	\centering
	\includegraphics[width=\textwidth]{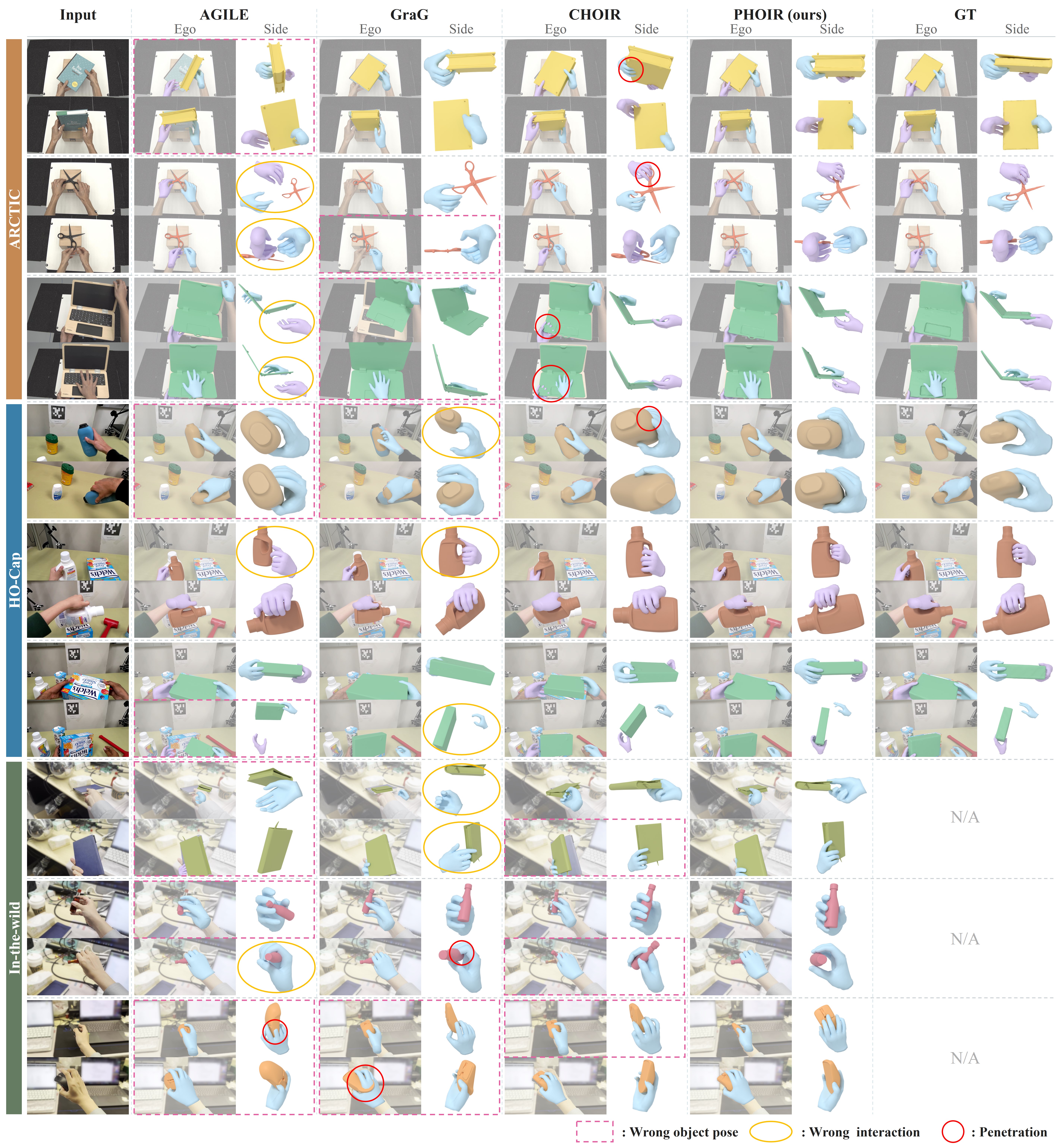}
    \caption{Additional qualitative comparison with optimization-based HOI reconstruction pipelines.}
	\label{fig:add_comp}
\end{figure*}

\noindent\textbf{Additional Comparisons.}
\Cref{fig:add_comp} provides additional comparisons with AGILE~\cite{agile}, GraG~\cite{grag}, and CHOIR~\cite{choir} on ARCTIC, HO-Cap, and in-the-wild clips.

\begin{figure*}[!t]
	\centering
	\includegraphics[width=\textwidth]{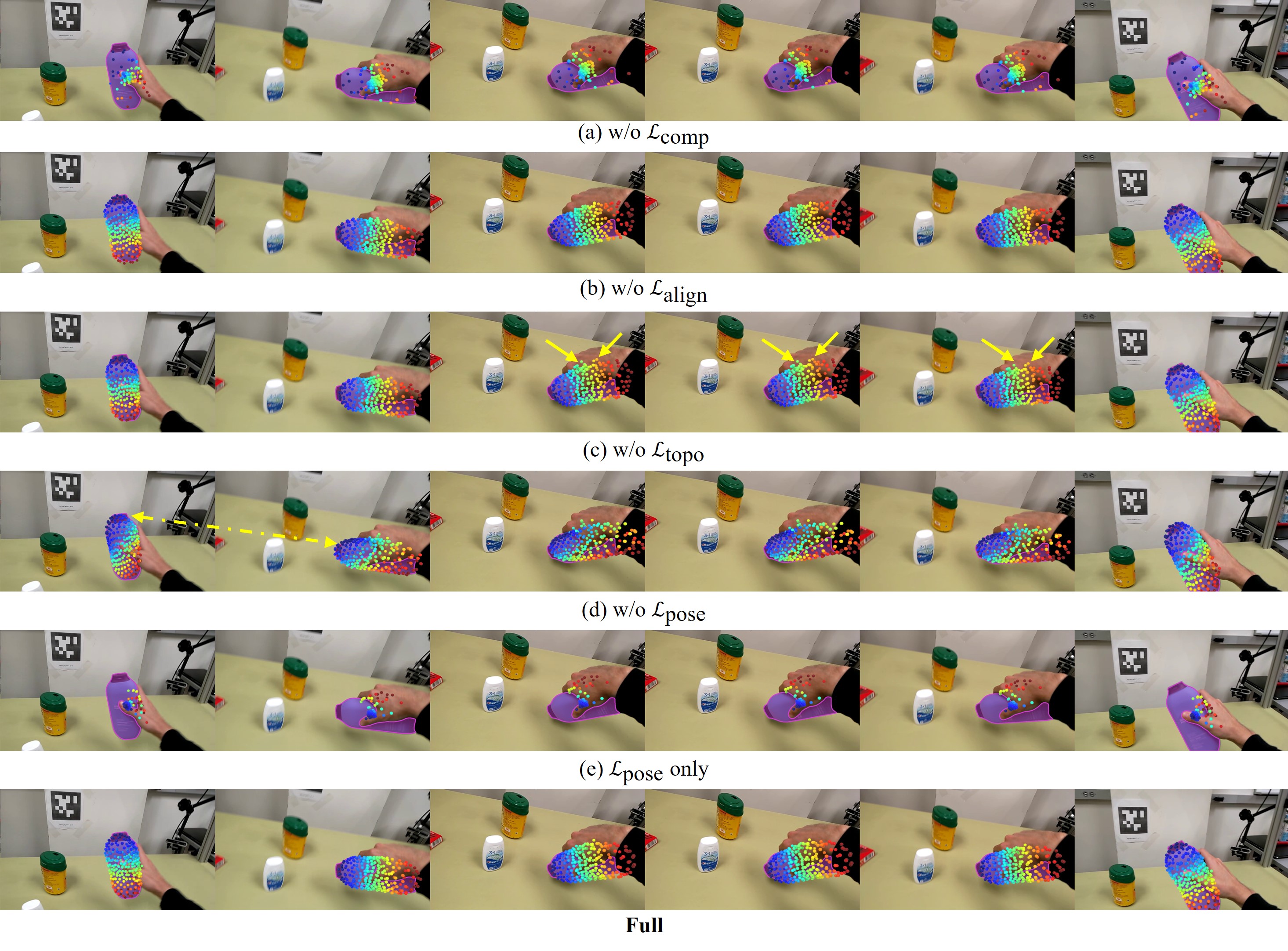}
    \caption{Visualization of predicted object points under different loss combinations. Each row shows the object point predictions for six equally spaced frames in the clip.}
	\label{fig:ablation_points}
\end{figure*}

\begin{table}[t!]
\centering
\caption{Ablation study on object-related losses. ARE and RPE\textsubscript{r} are in degrees. ATE and RPE\textsubscript{t} are in mm. Highlighting follows \cref{tab:comparison_real}}
\label{tab:ablation_loss}
\footnotesize
\setlength{\tabcolsep}{2.5pt}
\begin{tabularx}{\columnwidth}{@{}X*{8}{c}@{}}
\toprule
\multirow{2}{*}{Variant}
& \multicolumn{4}{c}{ARCTIC}
& \multicolumn{4}{c}{HO-Cap} \\
\cmidrule(lr){2-5}\cmidrule(l){6-9}
& ARE$\downarrow$ & ATE$\downarrow$ & RPE\textsubscript{r}$\downarrow$ & RPE\textsubscript{t}$\downarrow$
& ARE$\downarrow$ & ATE$\downarrow$ & RPE\textsubscript{r}$\downarrow$ & RPE\textsubscript{t}$\downarrow$ \\
\midrule

w/o $\mathcal{L}_{\text{comp}}$ &  29.69 & 33.47 & 2.09 & 4.16
& 15.38 & \bestscore{24.44} & 1.40 & 3.20 \\

w/o $\mathcal{L}_{\text{align}}$ &  9.07 & \secondscore{28.61} & 1.85 & \secondscore{3.91}
& \secondscore{6.99} & 25.30 & 1.35 & 3.17 \\

w/o $\mathcal{L}_{\text{topo}}$  &  \secondscore{8.93} & \bestscore{28.33} & \bestscore{1.64} & 3.95
&  7.37 & 24.98 & 1.35 & \bestscore{2.95} \\

w/o $\mathcal{L}_{\text{pose}}$   & 37.32 & 32.31 & 2.12 & 4.53
& 27.31 & 25.02 & \bestscore{1.14} & 3.14 \\

$\mathcal{L}_{\text{pose}}$ only  & 37.78 & 34.99 & 2.62 & 4.41 & 22.37 &  \secondscore{24.87} & 1.51 & 3.15 \\

\midrule

\textbf{Full}
& \bestscore{8.80} & 28.74 & \secondscore{1.69} & \bestscore{3.88}
& \bestscore{6.75} & 25.21 & \secondscore{1.22} & \secondscore{3.09} \\
\bottomrule
\end{tabularx}
\end{table}

\noindent\textbf{Ablation Study on Object-Related Losses.}
In \cref{tab:ablation_loss}, we report the performance of \methodName{} without optimization when disabling individual losses, and we visualize the completed object points under these settings in \cref{fig:ablation_points}. The \textbf{Full} row matches \textbf{Full model} in \cref*{tab:ablation} of the main paper.
We find that $\mathcal{L}_{\text{comp}}$ and $\mathcal{L}_{\text{pose}}$ are fundamental, whereas $\mathcal{L}_{\text{align}}$ and $\mathcal{L}_{\text{topo}}$ serve as auxiliary losses. Below, we analyze the effect of each loss individually.
\begin{itemize}
\item{$\mathcal{L}_{\text{comp}}$.} Without $\mathcal{L}_{\text{comp}}$, as shown in \cref{fig:ablation_points}(a) and (e), the completed points no longer cover the object shape. Under $\mathcal{L}_{\text{pose}}$, the predicted points still follow object rotation to some extent, but they are unstable without a shape constraint, as reflected by the high AREs. Therefore, although the goal of object completion in \methodName{} is to track object poses, $\mathcal{L}_{\text{pose}}$ alone is insufficient without object-completion supervision.

\item{$\mathcal{L}_{\text{align}}$.} Because the training data provides precise annotations of object shapes and poses, the objective of $\mathcal{L}_{\text{align}}$ is mostly covered by $\mathcal{L}_{\text{comp}}$. Adding $\mathcal{L}_{\text{align}}$ yields marginal gains on most metrics. Comparing \cref{fig:ablation_points}(a) and (e) shows that $\mathcal{L}_{\text{align}}$ imposes a weak constraint encouraging the object points to cover the observed object geometry.

\item{$\mathcal{L}_{\text{topo}}$.} As shown in \cref{fig:ablation_points}(c), the completed object points still maintain a consistent topology even without $\mathcal{L}_{\text{topo}}$. This is because $\mathcal{L}_{\text{pose}}$ also requires the point clouds to share the same topology. Without $\mathcal{L}_{\text{topo}}$ as an auxiliary loss, the completed shape is slightly degraded, as marked by the yellow arrows in \cref{fig:ablation_points}(c).

\item{$\mathcal{L}_{\text{pose}}$.} Without $\mathcal{L}_{\text{pose}}$, as shown in \cref{fig:ablation_points}(d), the points still complete the object with a consistent topology. However, for the highly symmetric bottle, the same side of the completed point cloud sometimes fits one side of the bottle and sometimes the other. Consequently, this variant performs poorly at tracking object rotation.
\end{itemize}

%% file: sec/supp/7_limitations.tex
\section{Limitations and Future Work}
\label{sec:limitation}
\begin{figure*}[!t]
	\centering
	\includegraphics[width=\textwidth]{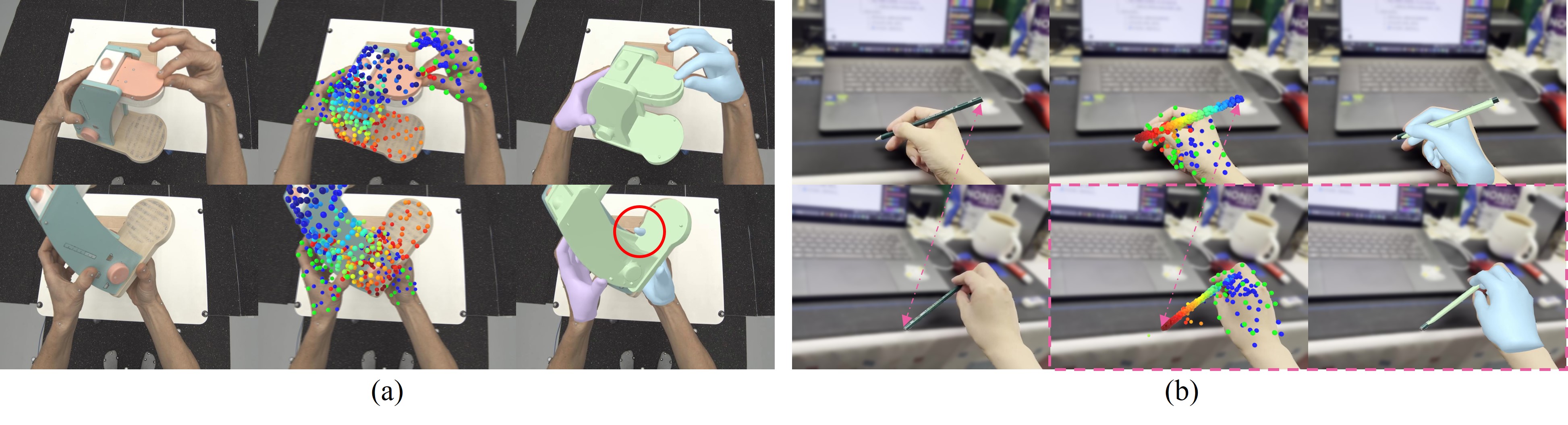}
    \caption{Failure cases of \methodName{}. For each case, we show the input frames, the predicted landmarks and completed object points, and the reconstruction. (a) The occluded right hand penetrates the object mesh. (b) The points representing the pencil tip are incorrectly aligned with the opposite end of the pencil, which leads to a wrong object pose (dashed box).}
	\label{fig:failures}
\end{figure*}

As shown in \cref{fig:failures}, \methodName{} may fail on heavily occluded hands or on tiny, thin objects.
When a hand is heavily occluded, no reliable depth is available to guide the landmarks, which sometimes causes penetration.
Because tiny or thin objects occupy only a small fraction of the image, \methodName{} also struggles to estimate their fine geometric details reliably.
In \cref{fig:failures}(b), for example, the topology-consistent completion of the \methodName{} model incorrectly aligns the points representing the pencil tip with the opposite end of the pencil.
This is partially due to the training data, since such tiny or thin objects are rare in both the real datasets and \datasetName{}.
Adding more such objects to the training data may improve the performance of \methodName{} on them.

\methodName{} uses object meshes generated by SAM 3D~\cite{sam3d}, which are independent of the point clouds completed by the \methodName{} model.
Using the completed point clouds to condition object mesh generation is worth exploring.
The \methodName{} model is also limited to completing a single rigid object.
Extending it to articulated objects and multiple objects is a promising direction for future work.